\documentclass[10pt,twocolumn,letterpaper]{article}
\usepackage[pagenumbers]{cvpr}

\usepackage{colortbl}
\definecolor{galadrivemain}{gray}{0.92}

\usepackage[english]{babel}
\usepackage{graphicx,amsmath,amssymb,booktabs,mathtools,multirow,makecell,tabularx,adjustbox,placeins}
\usepackage{microtype}
\usepackage{needspace}
\definecolor{cvprblue}{rgb}{0.21,0.49,0.74}
\usepackage[pagebackref,breaklinks,colorlinks,allcolors=cvprblue]{hyperref}
\hypersetup{
  pdftitle={GaLaDrive: An Efficient World-Action Model in Semantic Gaussian Latent Space},
  pdfauthor={Sibing Yang, Haoang Lu, Zhenye Wang, Junnan Qi, Jianbo Zhao, Jie Cheng},
  pdfsubject={World-action modeling for autonomous driving}
}
\title{GaLaDrive: An Efficient World-Action Model in Semantic Gaussian Latent Space}
\ifcsname lx@InvisibleTimes\endcsname
  \usepackage{authblk}
  \author[1]{Sibing Yang}
  \author[2]{Haoang Lu}
  \author[3]{Zhenye Wang}
  \author[4]{Junnan Qi}
  \author[3]{Jianbo Zhao}
  \author[3]{Jie Cheng}
  \affil[1]{The University of Tokyo}
  \affil[2]{Xi'an Jiaotong University}
  \affil[3]{Yinwang Intelligent Technologies Co., Ltd.}
  \affil[4]{Peking University}
\else
\author{%
  Sibing Yang\textsuperscript{1,*}\quad
  Haoang Lu\textsuperscript{2}\quad
  Zhenye Wang\textsuperscript{3}\quad
  Junnan Qi\textsuperscript{4}\quad
  Jianbo Zhao\textsuperscript{3}\quad
  Jie Cheng\textsuperscript{3}\\[0.4em]
  {\normalsize\textsuperscript{1}The University of Tokyo\quad
  \textsuperscript{2}Xi'an Jiaotong University}\\
  {\normalsize\textsuperscript{3}Yinwang Intelligent Technologies Co., Ltd.\quad
  \textsuperscript{4}Peking University}\\[0.2em]
  {\small\textsuperscript{*}Corresponding author: 
  \href{mailto:syangkay@iis.u-tokyo.ac.jp}{\texttt{syangkay@iis.u-tokyo.ac.jp}}\qquad
  Code: \href{https://github.com/SYangKay/GaLaDrive}{\nolinkurl{github.com/SYangKay/GaLaDrive}}}%
}
\fi
\begin{document}
\maketitle
\ifcsname lx@InvisibleTimes\endcsname
  \begin{center}
    Corresponding author: Sibing Yang
    (\href{mailto:syangkay@iis.u-tokyo.ac.jp}{\texttt{syangkay@iis.u-tokyo.ac.jp}})\\
    Code: \href{https://github.com/SYangKay/GaLaDrive}{\nolinkurl{github.com/SYangKay/GaLaDrive}}
  \end{center}
\fi
\begin{abstract}
World--action models (WAMs) support predictive planning for autonomous driving by jointly learning future world states and driving actions. Most existing WAMs build on video generation models, which must capture both scene dynamics and visual appearance. These methods typically rely on large pretrained video generation models, resulting in high parameter counts and inference costs. We therefore ask whether a compact 3D semantic scene representation can provide more direct information about world dynamics for planning, without making visual appearance the prediction target. We propose GaLaDrive, an efficient WAM that models world dynamics in semantic Gaussian latent space. GaLaDrive first fuses multi-view camera observations into a unified 3D semantic Gaussian scene. An autoencoder then compresses this scene into a compact latent representation. A Mixture-of-Transformers architecture connects world and action experts through world-to-action attention. With 421M online parameters, GaLaDrive achieves 90.0 and 36.7 EPDMS on NAVSIM v2 Navtest and Navhard, respectively. These results show that compact semantic Gaussian latents can provide useful predictive information for driving, offering a lightweight and efficient alternative to video-based world--action modeling.
\end{abstract}

\begin{figure}[t]
  \centering
  \includegraphics[width=\columnwidth]{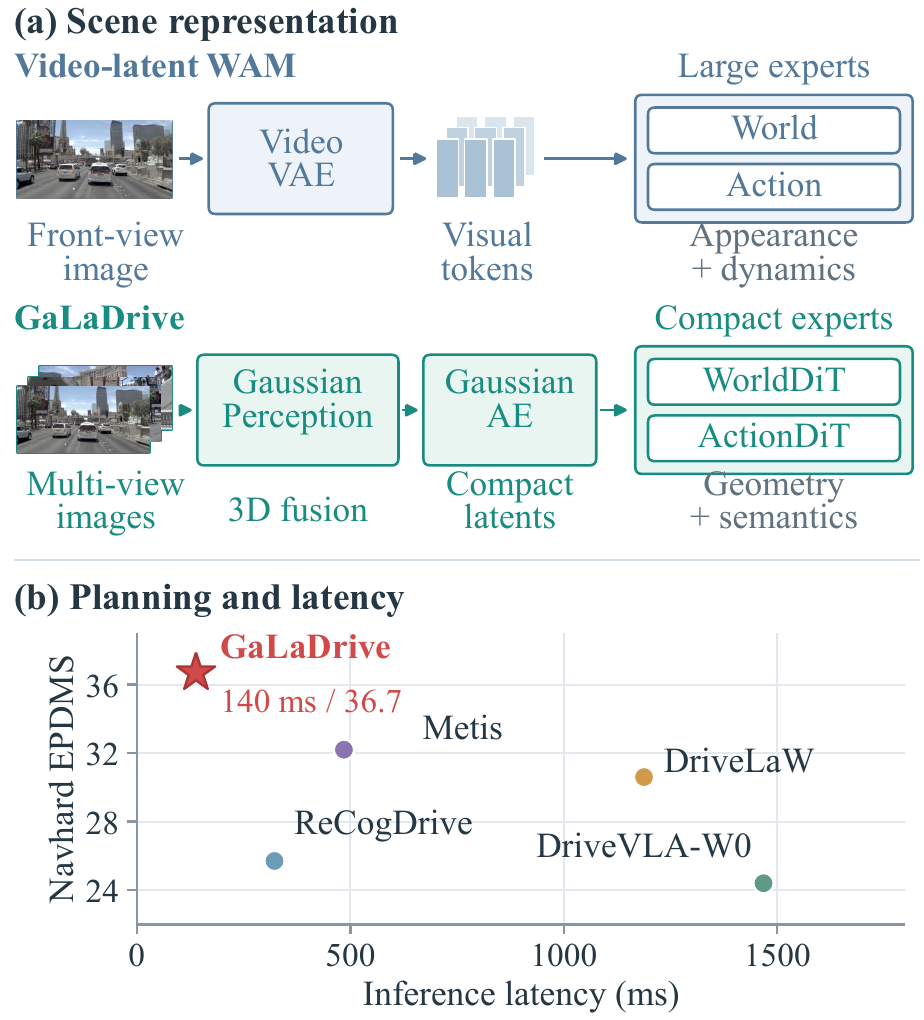}
  \caption{Efficient world--action modeling with semantic Gaussian latents. (a) A video-latent WAM with front-view input and GaLaDrive with multi-view input. GaLaDrive fuses and compresses the scene before world--action modeling. (b) Navhard EPDMS versus inference latency~\cite{li2026recogdrive,li2026metis,xia2026drivelaw,li2026drivevlaw0}. Higher and further left is better.}
  \label{fig:intro_comparison}
\end{figure}

\section{Introduction}
\label{sec:introduction}

Reliable driving requires understanding the current scene,
anticipating its evolution, and generating executable ego
trajectories. World--action models (WAMs) combine future-scene
prediction with action generation, bringing predictive
representations into driving
policies~\cite{xia2026drivelaw,xu2026eponav2,li2026metis}.
Through scene and trajectory supervision, these models learn
both how the environment changes and how the ego vehicle
should act.

Large-scale video generation models provide a strong basis
for world--action modeling. Video pretraining learns priors
on object motion and scene
changes~\cite{blattmann2023svd,xing2025videosurvey,shen2026wamsurvey}.
However, video latents represent texture, lighting, and
appearance alongside road geometry and traffic dynamics.
Modeling these factors together requires substantial
representation capacity, and these methods often rely on
large pretrained video generation models,
such as Wan~\cite{wan2025wan}, with high inference costs.
Fast-WAM~\cite{fastwam} removes future video tokens and
iterative video denoising at inference, using the video
backbone as a single-pass world encoder. The encoding cost
of the large backbone remains.
Faster-WAM~\cite{fasterwam} further shows that retaining
future context at inference improves robustness under
distribution shifts in robotic manipulation.
These findings highlight the need to preserve useful
predictive information while controlling its computational
cost.

World modeling for autonomous driving serves a more
specific decision-making goal than general video generation.
Road structure and traffic rules constrain the ego vehicle's
feasible motion, while planning-relevant semantic categories have
relatively stable definitions.
Driving decisions depend heavily on the geometry, spatial
relationships, and temporal changes of these scene elements.
Explicit geometry and semantics therefore provide useful
domain priors for world modeling.
We argue that driving world models should organize their
representations around these decision-relevant attributes
and use their limited capacity to learn how the scene evolves.

Semantic Gaussians provide a structured 3D representation
for modeling driving scenes and their
dynamics~\cite{huang2024gaussianformer,gem}.
Unlike video latents or Radiance-field Gaussians for
3D scene reconstruction
that encode both scene changes and
visual appearance, semantic Gaussians describe the
environment through geometric and class attributes.
They do not require detailed
appearance factors as reconstruction targets, allowing
future prediction to focus on changes in road structure,
traffic participants, and their spatial relationships.
Compared with dense voxel-based semantic occupancy,
Gaussian primitives adapt their centers, scales, and
orientations to local scene structure, avoiding uniform
feature allocation across a dense grid.
Their continuous geometric parameters also describe
positions and shapes without restricting them to fixed
voxel boundaries. Changes in local geometry can therefore
be expressed through geometric attributes, providing a
structured basis for modeling scene evolution.

Recent Gaussian-based methods model scene evolution through
explicit motion representations~\cite{gem,latentworld,gswam4d}.
For example, 4DGS-WAM~\cite{gswam4d} transforms observed
object Gaussians and reuses the reconstructed background.
These operations alone cannot generate newly appearing
objects or previously unseen background.
This limitation is particularly relevant to driving,
where ego motion and changing occlusions continually reveal new scene content.

Diffusion Transformers (DiTs)~\cite{peebles2023dit} have been successfully used to predict future scenes in video-based WAMs~\cite{zhang2025epona,xia2026drivelaw}. By generating complete future states from noise, these models can synthesize newly appearing content without being limited to transformations of observed scene elements.
GWM~\cite{gwm} further demonstrates future-state generation
in Gaussian latent space for robotic manipulation.
Its renderable Gaussians, however, also encode view-dependent appearance, so future prediction still
involves visual reconstruction.

We introduce GaLaDrive, which jointly models future world states and driving actions in a compact 3D semantic Gaussian latent space. Gaussian Perception fuses multi-view observations into a unified semantic scene and learns its geometry and semantics through occupancy supervision. Gaussian auto-encoder(GaussianAE) further compresses the scene into a compact, decodable latent representation through geometric and semantic attribute reconstruction. Learnable slot positional embeddings are shared by the encoder and decoder to provide a consistent slot reference during scene compression and reconstruction. WorldDiT and ActionDiT form a Mixture-of-Transformers (MoT)~\cite{liang2025mot}, trained with joint flow matching~\cite{lipman2023flowmatching} to conditionally generate future scenes and trajectories. Given the current scene, WorldDiT jointly generates future latent states from noise. ActionDiT reads intermediate world features through one-way attention, using representations learned from future-scene supervision to generate trajectories. This design reduces the size of the world representation and the burden of appearance reconstruction, enabling efficient joint world--action modeling. Figure~\ref{fig:intro_comparison} summarizes the representation and compares planning performance with inference latency. Our main contributions are:
\Needspace{4\baselineskip}
\begin{itemize}
    \item \textbf{A compact semantic Gaussian representation for world--action modeling.}
    We fuse multi-view observations in 3D and use GaussianAE to compress road structure, traffic participants and their spatial relationships into a compact, decodable latent representation. This reduces the cost of detailed appearance reconstruction, allowing small models to learn world dynamics.

    \item \textbf{GaLaDrive, an efficient framework for joint world--action generation.}
    MoT interaction and joint flow matching allow the action expert to directly use world features learned by predicting future Gaussian latents. Reusing intermediate world features across action iterations reduces online inference costs while providing predictive scene information for trajectory generation.

    \item \textbf{High-quality planning with a small model on challenging and regular scenes.}
    GaLaDrive achieves 36.7 and 90.0 EPDMS on Navhard and Navtest, respectively, with only 421M parameters. Its end-to-end inference takes 140\,ms on a single NVIDIA A100, offering lower latency than the compared video-based WAMs. These results demonstrate that semantic Gaussian latents support accurate and efficient world--action modeling.
\end{itemize}

\begin{figure*}[t]
  \centering
  \includegraphics[width=\textwidth]{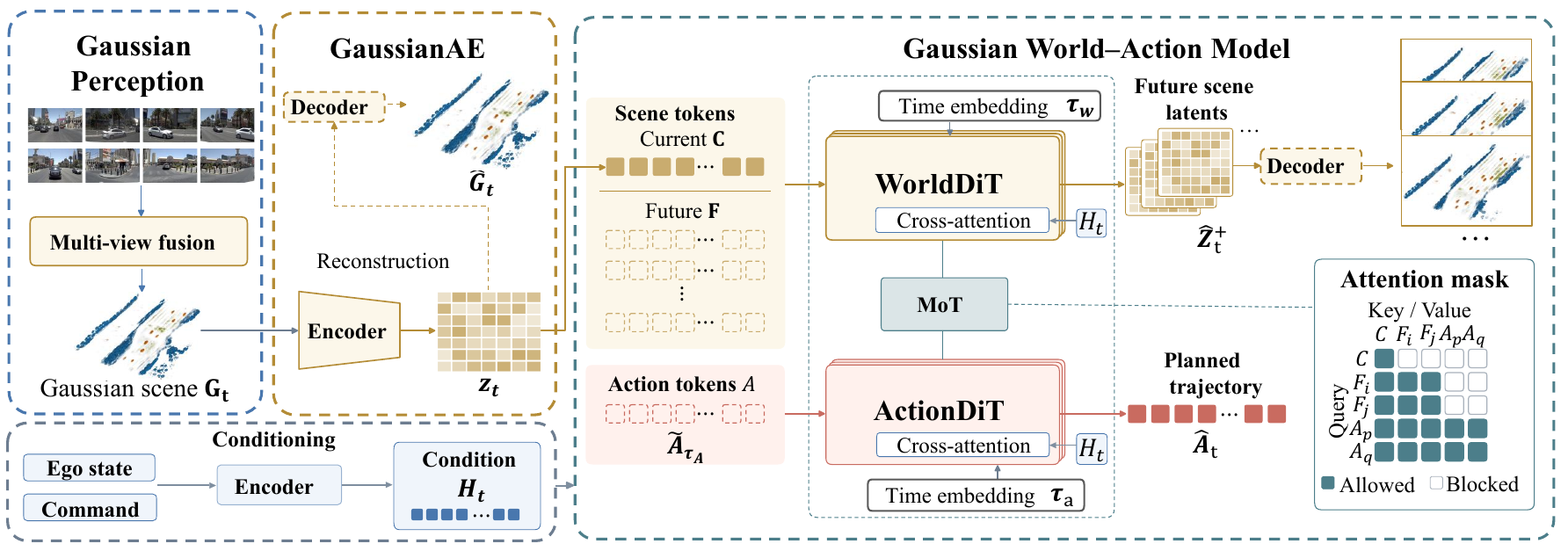}
  \caption{Overview of GaLaDrive. Gaussian Perception fuses surround-view images into a 3D semantic Gaussian scene, which GaussianAE compresses into a compact latent representation. WorldDiT predicts future scene latents, while ActionDiT reads intermediate world features through one-way MoT attention to generate the ego trajectory. Both experts receive ego-state and navigation conditions. Gaussian Perception and GaussianAE are trained with occupancy supervision and Gaussian attribute reconstruction, respectively, and remain frozen during subsequent training. We first pretrain WorldDiT to predict future scenes, then jointly train the world and action experts through flow matching with scene and trajectory supervision.}
  \label{fig:overview}
\end{figure*}

\section{Related work}
\label{sec:related}

\subsection{World--Action Models}
Existing world--action models differ in how future-scene
representations support action generation.
DriveLaW~\cite{xia2026drivelaw} conditions a diffusion planner
on video-model features, which are cached and
reused during trajectory generation.
EponaV2~\cite{xu2026eponav2} supervises future representations
with image, depth, and semantic prediction and uses
these representations to condition a flow-matching planner.
Drive-JEPA~\cite{drivejepa2026} combines predictive video
representations learned through V-JEPA with
multimodal trajectory distillation for planning.

Other methods focus on how world and action experts interact
during training and inference.
Fast-WAM~\cite{fastwam} jointly trains video and action experts
with MoT, then uses the video backbone as a single-pass
observation encoder at inference.
Metis~\cite{li2026metis} uses asymmetric attention to jointly
train video and action experts while allowing trajectory
generation without future-video synthesis in driving and
urban navigation.
Faster-WAM~\cite{fasterwam} retains future context through a
single video-expert pass and selectively reuses its features
during action generation.

\subsection{Gaussian-Based Future Scene Modeling}
Gaussian-based world models use different representations
and mechanisms to describe scene dynamics.
In robotic manipulation, GWM~\cite{gwm} compresses renderable
Gaussians with a 3D variational autoencoder and predicts
future states with an action-conditioned DiT.
For driving scenes, 4DGS-WAM~\cite{gswam4d} separates the
static background from dynamic objects, reusing the
reconstructed background and predicting transformations
of object Gaussians.

For semantic scene modeling, GEM~\cite{gem} represents
geometry, temporal support, and motion with continuous-time
Gaussians, supporting occupancy queries at arbitrary
timestamps and ego-trajectory prediction.
LatentWorld~\cite{latentworld} encodes semantic occupancy into
entity latents that decode into semantic Gaussians.
It uses separate layout, feature, and motion DiTs for scene
generation, with outpainting to extend the scene into
new regions.
GaLaDrive jointly generates complete future scene latents
and driving trajectories in a compressed semantic Gaussian
space, with the action expert reading intermediate world
features for planning.
\section{Method}
\label{sec:method}

GaLaDrive jointly models future scenes and driving trajectories
in semantic Gaussian latent space (Figure~\ref{fig:overview}).
Given current camera images
$\mathcal I_t=\{I_t^{(v)}\}_{v=1}^{V}$,
camera calibration $\Pi$, causal ego state $s_t$, and
navigation command $c_t$, it predicts the trajectory
$A_t=[(x_k,y_k,\psi_k)]_{k=1}^{T}\in\mathbb{R}^{T\times3}$
in the ego coordinate frame.

\subsection{Semantic Gaussian Scene Encoding and Compression}

\begin{figure}[t]
  \centering
  \includegraphics[width=\columnwidth]
  {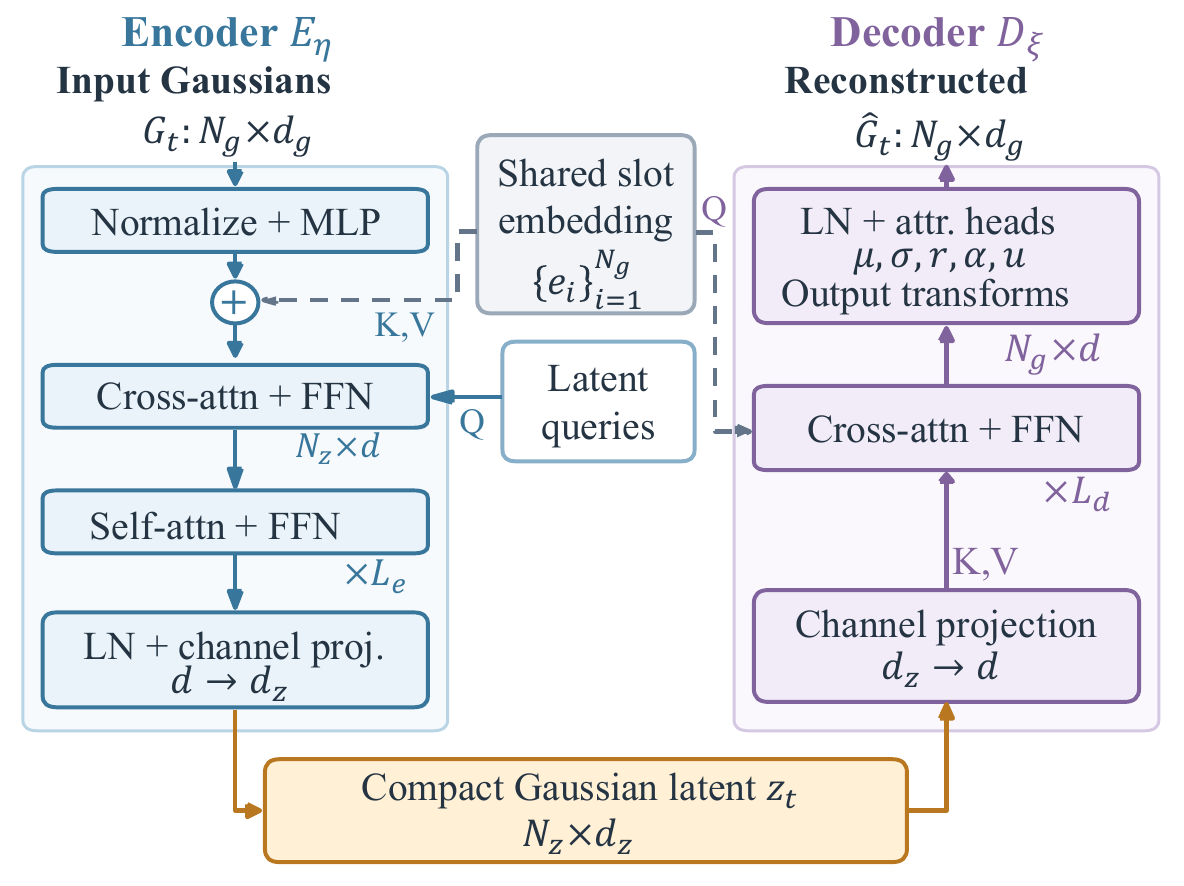}
  \caption{Gaussian AE architecture. Learned latent queries
  compress Gaussian attributes into a compact scene
  representation. Shared slot positional embeddings identify
  encoder inputs and serve as decoder queries. Separate
  attribute heads reconstruct geometric and semantic attributes.
  $L_e$ and $L_d$ denote the numbers of encoder and decoder blocks.}
  \label{fig:gaussian_ae}
\end{figure}

Inspired by GaussianSeed~\cite{li2026gaussianseed},
Gaussian Perception aggregates multi-view image features with
learnable seed queries and progressively expands their updated
features into semantic Gaussians.
Feature interaction remains on the compact seed set to reduce
computation.
The resulting scene is
$G_t=P_\phi(\mathcal I_t,\Pi)=[g_{t,1},\ldots,g_{t,N_g}]\in\mathbb{R}^{N_g\times d_g}$,
where each primitive
$g_{t,i}=(\mu_{t,i},\sigma_{t,i},r_{t,i},\alpha_{t,i},u_{t,i})$
contains a center, scale, unit rotation quaternion, opacity, and semantic
probabilities~\cite{huang2024gaussianformer}.
The frontend is trained with semantic occupancy supervision
through Gaussian-to-voxel aggregation.

GaussianAE is a deterministic autoencoder that learns
a compact, decodable scene representation through
geometric and semantic attribute reconstruction:
$z_t=E_\eta(G_t)\in\mathbb{R}^{N_z\times d_z}$ and
$\hat{G}_t=D_\xi(z_t)$,
where $N_zd_z\ll N_gd_g$ and $d_g$ is the Gaussian attribute
dimension.

Reconstruction is supervised at corresponding Gaussian slots.
To make the frontend's slot identities available during
compression, we add learnable slot embeddings $e_i$ to the
Gaussian attribute features and reuse them as decoder queries.
This provides a shared index reference for encoding and
reconstructing the ordered Gaussian representation:
$h_{t,i}=f(\bar{g}_{t,i})+e_i$,
where $f$ embeds the transformed and normalized attributes
$\bar{g}_{t,i}$.
The embeddings identify representation slots, while
$\mu_{t,i}$ encodes 3D position.
The decoder reuses $e_i$ as queries to reconstruct the
corresponding slots, supporting consistent scene encoding
for temporal modeling.

As shown in Figure~\ref{fig:gaussian_ae}, $N_z$ latent queries
aggregate Gaussian features through cross-attention and
latent self-attention, followed by a channel projection
from width $d$ to $d_z$.
The decoder projects the latents back to width $d$ and
reconstructs attributes through slot-query cross-attention
and separate prediction heads.
Self-attention operates only on latent tokens to limit
computation.
The reconstruction objective is
\begin{equation}
\mathcal{L}_{\mathrm{AE}}
=
\sum_{p\in\{\mu,\sigma,r,\alpha,u\}}
\lambda_p\,
\ell_p\!\left(\hat{G}_t^{(p)},G_t^{(p)}\right).
\label{eq:gaussian_ae_reconstruction}
\end{equation}
We use robust regression for positions and log-scales,
a quaternion-sign-invariant loss for rotations,
binary cross-entropy for opacity, and weighted regression
for semantic probabilities.

The same encoding pipeline produces the current condition
$z_t$ and future training targets
$Z_t^+=[z_{t+1},\ldots,z_{t+T}]\in\mathbb{R}^{T\times N_z\times d_z}$.
Gaussian Perception and Gaussian AE remain frozen during
world pretraining and joint training.

\subsection{Semantic Gaussian based World--Action Modeling with MoT}

We connect WorldDiT and ActionDiT through layer-wise
Mixture-of-Transformers (MoT) attention~\cite{liang2025mot}.
Each expert has its own projections and feed-forward networks.
An MLP encodes the causal ego state, and a navigation-command
embedding is added to form context tokens $H_t$, which both
experts read through cross-attention.

Conditioned on $z_t$, WorldDiT jointly generates complete future
scene latents from noise, without restricting prediction
to transformations of observed primitives.
At flow time $\tau_w$, clean current tokens and noisy future
latents $\tilde Z^+_{\tau_w}$ pass through a shared input
projection and are concatenated along time.
WorldDiT predicts
\begin{equation}
(\hat v_w,\mathcal H_w)
=W_{\theta_w}(\tilde Z^+_{\tau_w},\tau_w\mid z_t,H_t),
\label{eq:world_velocity}
\end{equation}
where $\mathcal H_w$ contains the features from each world
layer and provides predictive context for ActionDiT.

We divide tokens into current world $C$, future world $F$,
and action $A$, with $C$ and $F$ sharing the world expert.
Learned latent-slot embeddings are added after the world
input projection and shared across frames.
Temporal rotary position embeddings (RoPE) are applied
to attention queries and keys.

With query rows and key columns ordered as current world $C$,
future world $F$, and action $A$, the binary block attention
mask is
\begin{equation}
M=
\begin{bmatrix}
1&0&0\\
1&1&0\\
1&1&1
\end{bmatrix},
\label{eq:attention_mask}
\end{equation}
where each entry represents a token block:
$1$ allows attention and $0$ blocks it.
Current tokens attend only to $C$, future tokens attend
to $C,F$, and action tokens attend to all three groups.
World features are thus computed independently of the
action state~\cite{fasterwam}, while gradients from the
action objective still propagate through these features
during joint training.

\subsection{Joint Training and Efficient Inference}

\noindent\textbf{Joint flow matching.}
We learn world and action velocity fields through
flow matching~\cite{lipman2023flowmatching}.
For normalized targets $Z_t^+$ and $A_t$, we independently
sample standard Gaussian noise $\epsilon_w,\epsilon_a$
and flow times $\tau_w,\tau_a\in[0,1]$.
The noise-to-data paths are
\begin{equation}
\begin{aligned}
\tilde Z^+_{\tau_w}
&=(1-\tau_w)\epsilon_w+\tau_w Z_t^+,\\
\tilde A_{\tau_a}
&=(1-\tau_a)\epsilon_a+\tau_a A_t.
\end{aligned}
\label{eq:flow_paths}
\end{equation}
Flow times are encoded separately from temporal positions
using sinusoidal embeddings and MLPs, and condition each
expert through adaptive layer normalization.
Clean observation tokens use a learned conditioning embedding.

ActionDiT predicts
$\hat v_a=A_{\theta_a}
(\tilde A_{\tau_a},\tau_a\mid\mathcal H_w,H_t)$.
The joint objective is
\begin{equation}
\begin{aligned}
\mathcal L_w
&=\mathbb E\!\left[
\|\hat v_w-(Z_t^+-\epsilon_w)\|_{\mathrm{mean}}^2
\right],\\
\mathcal L_a
&=\mathbb E\!\left[
\|\hat v_a-(A_t-\epsilon_a)\|_{\mathrm{mean}}^2
\right],\\
\mathcal L_{\mathrm{WAM}}
&=\lambda_w\mathcal L_w+\lambda_a\mathcal L_a.
\end{aligned}
\label{eq:joint_loss}
\end{equation}

Independent flow times expose ActionDiT to world features
at different noise levels and allow separate inference budgets.
We first pretrain WorldDiT with $\mathcal L_w$.
We then retain its weights, transfer compatible backbone
weights to ActionDiT, and separately initialize the action
input and output layers.
Joint training minimizes $\mathcal L_{\mathrm{WAM}}$.

\noindent\textbf{World-feature reuse and inference.}
One-way interaction allows world features to be reused
across action updates~\cite{fastwam,fasterwam}.
Starting from Gaussian noise, one WorldDiT forward pass
predicts the scene velocity and caches the current and
future keys and values from each layer as
$\mathcal C_w=\{(K_{w,\ell},V_{w,\ell})\}_{\ell=1}^{L}$, where $L$ is the number of world Transformer layers.
These features are computed at the initial noise level
and reused without re-encoding the updated scene latent.
For $S_a$ action integration steps with
$0=\tau_a^0<\cdots<\tau_a^{S_a}=1$, Euler integration gives
\begin{equation}
\begin{aligned}
\tilde A_{\tau_a^{j+1}}
&=\tilde A_{\tau_a^j}+\Delta\tau_a^j\,
A_{\theta_a}
(\tilde A_{\tau_a^j},\tau_a^j\mid\mathcal C_w,H_t),\\
\tilde A_{\tau_a^0}&=\epsilon_a,
\end{aligned}
\label{eq:action_euler}
\end{equation}
where $\Delta\tau_a^j=\tau_a^{j+1}-\tau_a^j$.
The default W1/A2 configuration reuses one world evaluation
for two action updates.

We denormalize the final trajectory to physical units.
Latent denormalization, Gaussian AE decoding, and occupancy
conversion are needed only for explicit scene outputs.
\section{Experiments}
\label{sec:experiments}
We evaluate planning quality, GPU memory use, and inference latency on NAVSIM v2. Ablation studies examine the roles of world supervision, scene representation, and information flow.

\subsection{Experimental setup}

\noindent\textbf{Implementation details.}
Gaussian Perception uses a ResNet-50--FPN backbone
initialized from OPUS~\cite{wang2024opus} to process eight
camera views at $320\times608$ resolution.
It uses 800 seed queries and outputs 28,800 semantic
Gaussians with 21 attributes per primitive.
GaussianAE produces a $512\times32$ latent representation.
WorldDiT and ActionDiT each use 12 layers, a hidden
dimension of 768, and 12 attention heads, with a
42-dimensional causal ego-state vector and a navigation
command as additional inputs.

While video-based WAMs often benefit from large pretrained
video generation models, we pretrain WorldDiT from scratch
to learn geometric and dynamic priors in semantic Gaussian
latent space.
For this purpose, we construct a dataset of 576,025 frames
with semantic occupancy labels by aligning the 2\,Hz nuPlan
recordings in OpenScene trainval~\cite{openscene2023,karnchanachari2024nuplan}
with NuPlan-Occ annotations~\cite{li2025nuplanocc}.
We refine the background labels using nuPlan HD maps to
introduce road and road-line classes while preserving the
remaining occupancy labels, yielding ten occupied semantic
classes and an empty class.
Only the training split is used to train Gaussian Perception
and GaussianAE and to pretrain WorldDiT; the validation split
is held out from training and used for occupancy evaluation.

WorldDiT is pretrained from scratch on temporal windows
containing the current scene and eight future scenes at
0.5\,s intervals, covering a 4\,s prediction horizon.
Joint training uses 85,109 navtrain samples for
100 epochs, with a global batch size of 192 and a
warmup--cosine learning-rate schedule.
All training stages use eight NVIDIA B200 GPUs.

\noindent\textbf{Navtest and Navhard. }
We evaluate on Navtest and Navhard using
NAVSIM v2~\cite{cao2025pseudosimulation}.
Navtest contains 12,146 real-world scenes and uses
single-stage non-reactive evaluation.
Navhard contains 450 real-world scenes and 5,462 synthetic
scenes and uses two-stage pseudo-closed-loop evaluation
with reactive traffic agents in both stages.
Navtest assesses overall planning quality across diverse
driving scenes, while Navhard emphasizes challenging
situations and recovery from deviations from expert
trajectories.

We report official EPDMS and its component metrics,
with separate Stage~1 and Stage~2 results for Navhard.
The metrics include no at-fault collisions (NC),
drivable area compliance (DAC), driving direction
compliance (DDC), traffic light compliance (TLC),
ego progress (EP), time to collision (TTC),
lane keeping (LK), history comfort (HC),
and extended comfort (EC).

\subsection{Main results}
\begin{table*}[t]
\centering
\caption{Planning performance on NAVSIM v2 Navhard under pseudo-closed-loop evaluation. Baseline results are taken from published benchmarks~\cite{li2026metis,xu2026eponav2,dauner2023pdm,li2026sgdrive}. $\dagger$: privileged inputs; $\ddagger$: reinforcement learning. Parameter counts follow the reported configurations. Bold marks the best result among learned planners for each metric, excluding reference agents.}
\label{tab:navhard}
\fontsize{8}{9.2}\selectfont
\setlength{\tabcolsep}{3.1pt}
\begin{tabular}{@{}>{\columncolor{white}[0pt][\tabcolsep]}l|l*{9}{c}|c|>{\columncolor{white}[\tabcolsep][0pt]}c@{}}
\toprule
Method & Stage & NC$\uparrow$ & DAC$\uparrow$ & DDC$\uparrow$ & TLC$\uparrow$ & EP$\uparrow$ & TTC$\uparrow$ & LK$\uparrow$ & HC$\uparrow$ & EC$\uparrow$ & EPDMS$\uparrow$ & Params.$\downarrow$ \\
\midrule
PDM-Closed$\dagger$ & S1 & 94.4 & 78.8 & 100.0 & 99.5 & 100.0 & 93.5 & 99.3 & 87.7 & 36.0 & 51.3 & \textemdash \\
 & S2 & 88.1 & 90.6 & 96.3 & 98.5 & 100.0 & 83.1 & 73.7 & 91.5 & 25.4 &  &  \\
\midrule[0.3pt]
\multicolumn{13}{l}{\textbf{\textit{Conventional end-to-end planners}}} \\
\midrule[0.3pt]
TransFuser~\cite{chitta2022transfuser} & S1 & 96.2 & 79.5 & 99.1 & 99.5 & 84.1 & 95.1 & 94.2 & 97.5 & 79.1 & 23.1 & \textbf{56M} \\
 & S2 & 77.7 & 70.2 & 84.2 & 98.0 & 85.1 & 75.6 & 45.4 & 95.7 & \textbf{75.9} &  &  \\
DiffusionDrive~\cite{liao2025diffusiondrive} & S1 & 96.8 & 86.0 & 98.8 & 99.3 & 84.0 & 95.8 & 96.7 & 97.6 & \textbf{79.6} & 27.5 & 60M \\
 & S2 & 80.1 & 72.8 & 84.4 & 98.4 & 85.9 & 76.6 & 46.4 & 96.3 & 72.8 &  &  \\
\midrule[0.3pt]
\multicolumn{13}{l}{\textbf{\textit{Vision--language planners}}} \\
\midrule[0.3pt]
SGDrive-IL & S1 & 95.8 & 87.6 & 97.8 & 99.8 & 84.4 & 94.7 & 92.9 & \textbf{97.8} & 28.9 & 25.5 & 2B \\
 & S2 & 79.4 & 65.4 & 79.1 & \textbf{98.9} & 88.9 & 75.3 & 42.7 & 96.4 & 29.6 &  &  \\
ReCogDrive~\cite{li2026recogdrive}$\ddagger$ & S1 & 96.4 & 78.9 & 98.7 & 99.8 & 82.6 & 95.6 & 94.4 & 97.6 & 74.2 & 25.7 & 2B \\
 & S2 & 80.2 & 65.0 & 82.4 & 98.7 & 85.2 & 76.9 & 43.8 & \textbf{96.6} & 71.8 &  &  \\
\midrule[0.3pt]
\multicolumn{13}{l}{\textbf{\textit{Video-based world--action models}}} \\
\midrule[0.3pt]
DriveVLA-W0~\cite{li2026drivevlaw0} & S1 & 96.8 & 83.3 & 99.0 & 99.6 & \textbf{84.6} & 95.3 & 96.4 & 97.6 & 78.2 & 24.4 & 7.5B \\
 & S2 & 76.8 & 64.3 & 79.9 & 98.3 & \textbf{89.2} & 75.0 & 46.8 & 95.8 & 53.1 &  &  \\
DriveLaW & S1 & 97.3 & 89.1 & 99.2 & 99.6 & 84.3 & 97.1 & 96.2 & \textbf{97.8} & 67.6 & 30.6 & 2.1B \\
 & S2 & 82.5 & 67.6 & 83.5 & 98.1 & 84.8 & 78.5 & 45.8 & 96.4 & 57.3 &  &  \\
EponaV2$\ddagger$ & S1 & 97.3 & 90.7 & 99.4 & \textbf{100.0} & 83.3 & \textbf{97.3} & 97.3 & 97.6 & 60.9 & 36.1 & 6.7B \\
 & S2 & \textbf{83.6} & \textbf{78.0} & 88.0 & \textbf{98.9} & 86.0 & \textbf{80.3} & 50.1 & 96.1 & 52.0 &  &  \\
Metis & S1 & 96.6 & 87.8 & 99.0 & 99.3 & 84.5 & 95.6 & \textbf{97.8} & \textbf{97.8} & 77.8 & 32.2 & 6.1B \\
 & S2 & 79.6 & 73.3 & 84.9 & 97.8 & 85.8 & 76.6 & 47.7 & 95.4 & 75.3 &  &  \\
\midrule[0.3pt]
\rowcolor{galadrivemain}
\textbf{GaLaDrive(ours)} & S1 & \textbf{97.6} & \textbf{92.4} & \textbf{99.6} & 99.6 & 84.1 & 96.0 & 97.6 & \textbf{97.8} & 74.7 & \textbf{36.7} & 421M \\
\rowcolor{galadrivemain}
 & S2 & 81.4 & 76.4 & \textbf{89.2} & 98.2 & 84.9 & 79.1 & \textbf{52.1} & 96.4 & 59.9 &  & \\
\bottomrule
\end{tabular}
\end{table*}

\begin{table*}[t]
\centering
\caption{Planning performance on NAVSIM v2 Navtest under single-stage evaluation. Baseline results are taken from published benchmarks~\cite{li2026metis,xu2026eponav2,li2025hydramdppp}. $\ddagger$: reinforcement learning. Parameter counts follow the reported configurations. Bold marks the best result among learned planners for each metric, excluding the human reference.}
\label{tab:navtest}
\fontsize{8}{9.2}\selectfont
\setlength{\tabcolsep}{3.1pt}
\begin{tabular}{@{}>{\columncolor{white}[0pt][\tabcolsep]}l|*{9}{c}|c|>{\columncolor{white}[\tabcolsep][0pt]}c@{}}
\toprule
Method & NC$\uparrow$ & DAC$\uparrow$ & DDC$\uparrow$ & TLC$\uparrow$ & EP$\uparrow$ & TTC$\uparrow$ & LK$\uparrow$ & HC$\uparrow$ & EC$\uparrow$ & EPDMS$\uparrow$ & Params.$\downarrow$ \\
\midrule
Human Agent & 100.0 & 100.0 & 99.8 & 100.0 & 87.4 & 100.0 & 100.0 & 98.1 & 90.1 & 90.3 & \textemdash \\
\midrule[0.3pt]
\multicolumn{12}{l}{\textbf{\textit{Conventional end-to-end planners}}} \\
\midrule[0.3pt]
TransFuser & 96.9 & 89.9 & 97.8 & 99.7 & 87.1 & 95.4 & 92.7 & 98.3 & 87.2 & 76.7 & 56M \\
Hydra-MDP++ & 97.2 & 97.5 & 99.4 & 99.6 & 83.1 & 96.5 & 94.4 & 98.2 & 70.9 & 81.4 & \textbf{53M} \\
DiffusionDrive~\cite{liao2025diffusiondrive} & 98.2 & 95.9 & 99.4 & 99.8 & 87.5 & 97.3 & 96.8 & 98.3 & 87.7 & 84.5 & 60M \\
\midrule[0.3pt]
\multicolumn{12}{l}{\textbf{\textit{Vision--language planners}}} \\
\midrule[0.3pt]
SGDrive-IL & 98.6 & 94.3 & 99.5 & \textbf{99.9} & 86.0 & 97.9 & 96.1 & 98.3 & 85.9 & 86.2 & 2B \\
ReCogDrive$\ddagger$ & 98.3 & 95.2 & 99.5 & 99.8 & 87.1 & 97.5 & 96.6 & 98.3 & 86.5 & 83.6 & 2B \\
\midrule[0.3pt]
\multicolumn{12}{l}{\textbf{\textit{World--action models}}} \\
\midrule[0.3pt]
DriveVLA-W0 & 98.4 & 95.2 & 99.4 & \textbf{99.9} & 86.6 & 97.9 & 97.8 & 98.3 & 82.7 & 86.9 & 7.5B \\
DriveLaW & \textbf{98.7} & 96.9 & 99.6 & 99.8 & 87.5 & \textbf{98.3} & 97.6 & \textbf{98.4} & 77.4 & 88.6 & 2.1B \\
Drive-JEPA~\cite{drivejepa2026} & 98.4 & \textbf{98.6} & 99.1 & 99.8 & 88.4 & 97.8 & 97.6 & 97.9 & 84.8 & 87.8 & 311M \\
Epona~\cite{zhang2025epona} & 97.1 & 95.7 & 99.3 & 99.7 & \textbf{88.6} & 96.3 & 97.0 & 98.0 & 67.8 & 85.1 & 2.5B \\
EponaV2 & 98.5 & 97.4 & 99.5 & \textbf{99.9} & 87.9 & 98.1 & 97.7 & 98.2 & 77.4 & 88.9 & 6.7B \\
Metis & 98.4 & 97.2 & 99.6 & 99.8 & 87.8 & 97.7 & 97.8 & \textbf{98.4} & \textbf{88.0} & 89.5 & 6.1B \\
\midrule[0.3pt]
\rowcolor{galadrivemain}
\textbf{GaLaDrive(ours)} & 98.3 & 98.1 & \textbf{99.8} & \textbf{99.9} & 87.7 & 97.9 & \textbf{98.5} & 98.2 & 81.4 & \textbf{90.0} & 421M \\
\bottomrule
\end{tabular}
\end{table*}

We primarily compare GaLaDrive with WAMs,
alongside representative end-to-end and vision-language
planners.
Our comparisons focus on how scene representations and
world modeling support planning with compact models.
GaLaDrive uses neither PDMS-based reinforcement
learning nor a learned trajectory scorer.

\noindent\textbf{Challenging scenes.}
We first evaluate GaLaDrive on the NAVSIM v2 Navhard benchmark to assess its planning ability in safety critical scenes. As shown in Table~\ref{tab:navhard}, GaLaDrive achieves 36.7 EPDMS in pseudo closed loop evaluation with 421M parameters, outperforming the compared conventional end-to-end planners, vision language planners, and video based world action models. In particular, it exceeds Metis (6.1B), which uses the same MoT joint modeling paradigm, by 4.5 points with approximately one-fourteenth as many parameters. It also outperforms EponaV2 (6.7B), which uses reinforcement learning, by 0.6 points. These results show that GaLaDrive supports effective planning in challenging reactive scenes with a compact model.

\noindent\textbf{Regular scenes.}
GaLaDrive achieves 90.0 EPDMS on Navtest, outperforming the compared conventional end-to-end planners, vision language planners, and world action models (Table~\ref{tab:navtest}). It exceeds Metis by 0.5 points and falls only 0.3 points below the human reference. This comparison shows that GaLaDrive performs well in regular scenes with a substantially smaller model than world action models built on video generation backbones, indicating that semantic Gaussian latents retain the scene information needed to generate driving trajectories.

\subsection{Model size and runtime efficiency}

\begin{table}[t]
\centering
\caption{Model size and inference cost.}
\label{tab:efficiency}
\fontsize{8}{9.2}\selectfont
\setlength{\tabcolsep}{2pt}
\begin{tabular}{lrrrrr}
\toprule
Model & Params.$\downarrow$ & \shortstack{Peak\\(GB)$\downarrow$} & \shortstack{Latency\\(ms)$\downarrow$} & \shortstack{Navhard\\EPDMS$\uparrow$} & \shortstack{Navtest\\EPDMS$\uparrow$} \\
\midrule
DriveVLA-W0 & 7.5B & 17.1 & 1468 & 24.4 & 86.9 \\
ReCogDrive & 2B & 5.1 & 322 & 25.7 & 83.6 \\
DriveLaW & 2.1B & 6.5 & 1188 & 30.6 & 88.6 \\
Epona & 2.5B & 13.5 & 1081 & \textemdash & 85.1 \\
Metis (main) & 6.1B & \textemdash & 480 & 32.2 & 89.5 \\
Metis (2 steps) & 6.1B & \textemdash & 170 & 31.2 & 89.2 \\
\rowcolor{galadrivemain}
GaLaDrive (Ours) & \textbf{421M} & \textbf{1.95} & \textbf{140} & \textbf{36.7} & \textbf{90.0} \\
\bottomrule
\end{tabular}
\end{table}

We compare model size, inference cost, and planning performance to assess the efficiency of GaLaDrive and WAMs built on video generation backbones. Peak GPU memory and inference latency are measured on a single NVIDIA A100 with batch size one. Table~\ref{tab:efficiency} summarizes these measurements together with the Metis configurations reported in its paper.

GaLaDrive uses 421M parameters and runs in 140\,ms with 1.95\,GB peak GPU memory. Compared with DriveLaW, it uses about one-fifth as many parameters, reduces peak memory by 70.0\%, and runs 8.5 times faster. Compared with DriveVLA-W0, it runs 10.5 times faster and uses 88.6\% less peak memory. The two step Metis configuration reports 170\,ms latency with 31.2 Navhard and 89.2 Navtest EPDMS. GaLaDrive takes 30\,ms less and improves the two planning scores by 5.5 and 0.8 points, respectively. Component level inference costs are reported in the supplementary material.

\begin{figure*}[t]
  \centering
  \includegraphics[width=\textwidth]{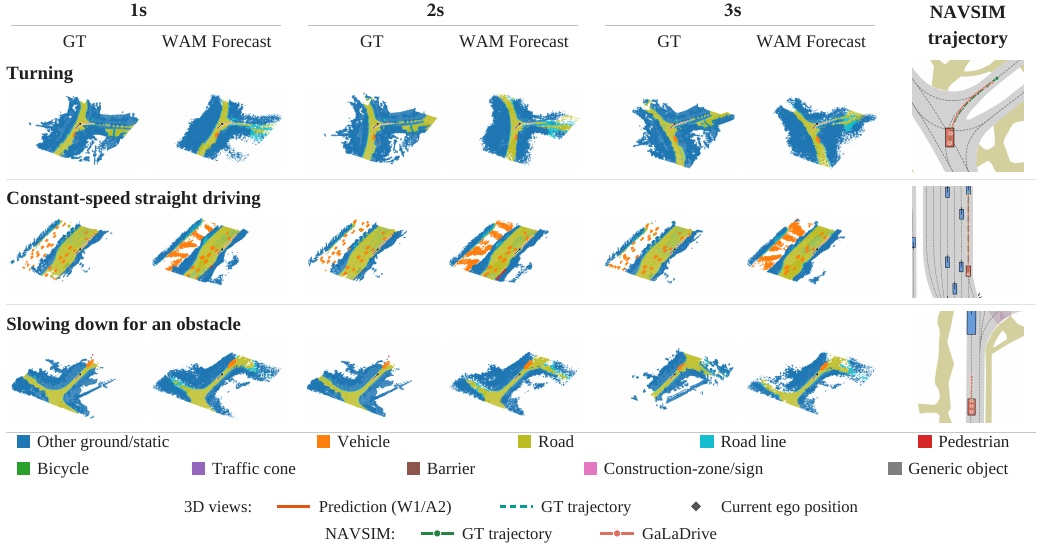}
  \caption{Future scene visualization for turning, constant-speed straight driving, and slowing down for an obstacle. Each time group compares ground truth (GT) and predicted scenes (WAM Forecast) at 1, 2, and 3\,s. The shared legend identifies semantic classes and trajectory overlays. The rightmost column shows NAVSIM trajectory visualizations.}
  \label{fig:future}
\end{figure*}

\subsection{Ablation studies}

\noindent\textbf{World branch and scene representation.}
To study the effect of the world branch,
Table~\ref{tab:world_branch} examines world supervision,
scene inputs, and scene representation.
Disabling the world loss while retaining the same
architecture and initialization reduces the scores to 33.2
and 88.3. This shows the benefit of maintaining
world supervision during joint training.

\begin{table}[t]
\centering
\caption{Effects of scene representation and world supervision
on planning. $\dagger$: uses only ego-state and navigation inputs.
The last row is our main model.}
\label{tab:world_branch}
\footnotesize
\setlength{\tabcolsep}{2.5pt}
\begin{tabular}{@{}>{\columncolor{white}[0pt][\tabcolsep]}lcccc>{\columncolor{white}[\tabcolsep][0pt]}c@{}}
\toprule
\multirow{2}{*}{\shortstack{Scene repr.}}
& \multirow{2}{*}{\shortstack{World pretrain}}
& \multicolumn{2}{c}{Stage 2 training}
& \multicolumn{2}{c}{EPDMS$\uparrow$} \\
\cmidrule(lr){3-4}
\cmidrule(lr){5-6}
& &
\shortstack{World loss} &
\shortstack{Action loss} &
Navhard & Navtest \\
\midrule
Gaussian
& $\checkmark$ & $\times$ & $\checkmark$
& 33.2 & 88.3 \\

\multicolumn{1}{c}{\textemdash$^{\dagger}$}
& $\times$ & $\times$ & $\checkmark$
& 17.8 & 68.3 \\

Occupancy
& $\checkmark$ & $\checkmark$ & $\checkmark$
& 24.8 & 83.2 \\
\midrule
\rowcolor{galadrivemain}
Gaussian
& $\checkmark$ & $\checkmark$ & $\checkmark$
& \textbf{36.7} & \textbf{90.0} \\
\bottomrule
\end{tabular}
\end{table}

To assess the overall benefit of Gaussian inputs
and world modeling, we compare against an ActionDiT
baseline conditioned only on ego state and navigation
and trained from scratch on navtrain.
It achieves 17.8 Navhard and 68.3 Navtest EPDMS,
compared with 36.7 and 90.0 for our main model.
These gains highlight the benefit of incorporating
Gaussian scene information into planning.

We also include an occupancy WAM baseline to compare scene representations.
It uses a FlashOCC-based perception frontend~\cite{yu2023flashocc} and a framewise VAE adapted from DOME~\cite{gu2024dome}.
With the same WorldDiT--ActionDiT architecture, GaLaDrive outperforms the occupancy based baseline by 11.9 and 6.8 EPDMS
points on Navhard and Navtest, respectively
(Table~\ref{tab:world_branch}).
The planning gains suggest that our Gaussians representation
provides a better basis than occupancy for retaining
useful scene structure for planning relevant dynamics,
by describing local scene structure through
continuous, spatially adaptive geometric attributes.
This comparison evaluates the complete scene representation
pipelines, including their perception and compression modules;
implementation details are given in the supplementary material.

\begin{table}[t]
\centering
\caption{Future semantic occupancy prediction with Gaussian
and voxel occupancy representations.
$\dagger$ denotes our implementation that replaces semantic
Gaussians with voxel occupancy while retaining the same
world--action architecture.}
\label{tab:forecast}
\fontsize{8}{9.2}\selectfont
\setlength{\tabcolsep}{7pt}
\begin{tabular}{lrrrr}
\toprule
\multirow{2}{*}{Method}
& \multicolumn{4}{c}{mIoU (\%)$\uparrow$} \\
\cmidrule(lr){2-5}
& 1\,s & 2\,s & 3\,s & 4\,s \\
\midrule
Occupancy baseline$\dagger$
& 10.26 & 8.23 & 6.56 & 5.29 \\
\rowcolor{galadrivemain}
GaLaDrive(ours)
& \textbf{12.55} & \textbf{11.58} & \textbf{10.59} & \textbf{9.37} \\
\bottomrule
\end{tabular}
\end{table}
To further assess future world prediction, we compare GaLaDrive with our occupancy-based baseline on the validation split of our occupancy dataset.
We decode the predicted Gaussian latents into semantic
occupancy and evaluate mIoU at 1, 2, 3, and 4\,s.
As shown in Table~\ref{tab:forecast}, GaLaDrive achieves
12.55\%, 11.58\%, 10.59\%, and 9.37\% mIoU, respectively,
outperforming the baseline at all four horizons.
Over this interval, GaLaDrive's mIoU decreases by 3.18
points, compared with 4.97 points for the baseline,
showing a smaller decline in prediction accuracy.

\noindent\textbf{Attention Mask.}
To study how information flow between the world and action branches affects planning,
Table~\ref{tab:masks} compares three attention masks between
action and future world tokens.
Each configuration is independently initialized from
the same world pretraining checkpoint and trained with the same navtrain budget.
MASK00 blocks interaction between them.
Allowing actions to read future world features
(MASK10) improves Navhard and Navtest EPDMS by 1.5 and 1.2
points respectively.
Further allowing future world tokens to read action
features (MASK11) lowers the scores to 32.8 and 86.3 and
increases latency to 154\,ms. These results show that
predictive world features benefit action generation, while
the reverse interaction provides no further gain. We
therefore use world to action attention.
\begin{table}[t]
\centering
\caption{Information flow between the world and action branches. Each arrow indicates the source read by the receiving branch. $F$ denotes future-world features, and $A$ denotes action features.}
\label{tab:masks}
\fontsize{8}{9.2}\selectfont
\setlength{\tabcolsep}{3.2pt}
\begin{tabular}{lccrrr}
\toprule
Mask & $A\leftarrow F$ & $F\leftarrow A$ & \shortstack{Navhard\\EPDMS$\uparrow$} & \shortstack{Navtest\\EPDMS$\uparrow$} & \shortstack{Latency\\(ms)$\downarrow$} \\
\midrule
MASK00 & $\times$ & $\times$ & 35.2 & 88.8 & \textbf{94 ms} \\
MASK11 & $\checkmark$ & $\checkmark$ & 32.8 & 86.3 & 154 ms \\
\midrule[0.3pt]
\rowcolor{galadrivemain}
MASK10(ours) & $\checkmark$ & $\times$ & \textbf{36.7} & \textbf{90.0} & 140 ms \\
\bottomrule
\end{tabular}
\end{table}

\noindent\textbf{World and action sampling steps.}
\begin{table}[t]
\centering
\caption{Sampling budget, planning performance, and latency.}
\label{tab:sampling}
\fontsize{8}{9.2}\selectfont
\setlength{\tabcolsep}{3.2pt}
\begin{tabular}{ccrrrr}
\toprule
\multicolumn{2}{c}{Steps} & \multicolumn{2}{c}{EPDMS$\uparrow$} & \multicolumn{2}{c}{Latency (ms)$\downarrow$} \\
\cmidrule(lr){1-2}
\cmidrule(lr){3-4}
\cmidrule(lr){5-6}
World & Action & Navhard & Navtest & WAM Core & Full \\
\midrule
\rowcolor{galadrivemain}
1 & 2 & 36.7 & 90.0 & \textbf{96} & \textbf{140} \\
\midrule[0.3pt]
1 & 5 & \textbf{37.1} & \textbf{90.3} & 176 & 225 \\
2 & 2 & 36.8 & 90.2 & 138 & 189 \\
2 & 5 & 36.9 & \textbf{90.3} & 215 & 265 \\
5 & 2 & 35.7 & 90.0 & 259 & 308 \\
5 & 5 & 35.5 & 90.1 & 339 & 389 \\
\bottomrule
\end{tabular}
\end{table}

To test whether the planning gains from additional integration steps justify their latency cost,
Table~\ref{tab:sampling} compares sampling budgets using the same checkpoint.
W1/A2 uses one world velocity field evaluation and two action
updates, achieving 36.7 Navhard and 90.0 Navtest EPDMS at
140\,ms. Increasing the action budget to W1/A5 improves these
scores by 0.4 and 0.3 points, respectively, but adds 85\,ms
of latency. More world evaluations do not consistently improve
planning: W2/A2 provides small gains, while W5/A2 and W5/A5
reduce Navhard EPDMS to 35.7 and 35.5 despite substantially
higher inference costs. These results indicate that the
Gaussian world expert can provide useful predictive features
with a single evaluation, and a small action sampling budget
already supports strong planning performance. We therefore
use W1/A2 as our mainline inference setting to balance planning
quality and latency.

\subsection{Qualitative analysis}
\label{sec:future_analysis}

Figure~\ref{fig:future} compares ground-truth and predicted
scenes at 1, 2, and 3\,s during turning, straight driving
at constant speed, and slowing down for an obstacle.
It shows that our Gaussian-based world expert captures changes in the
local scene structure as the ego vehicle moves, as well
as the motion of planning relevant traffic participants.
During turning, the predicted road layout changes with
the ego vehicle's heading. The straight-driving example
shows the relative motion of planning relevant vehicles.
In the slowing down scenario, GaLaDrive plans a trajectory
that slows the ego vehicle in response to the vehicle ahead,
consistent with the ground-truth driving behavior.
The official NAVSIM visualizations show that the planned
ego trajectories closely follow the ground-truth
trajectories across these three scenarios.

\section{Conclusion}
GaLaDrive jointly models future scenes and driving actions in semantic Gaussian latent space. Multi-view fusion and scene compression support compact world and action experts, while one-way interaction and feature reuse efficiently provide predictive context for planning. With 421M online parameters, GaLaDrive achieves strong planning performance in both regular and challenging scenes.

\FloatBarrier
\section*{LLM Usage Statement}
OpenAI's ChatGPT and Codex assisted with research discussions, literature searches, code implementation, the development of experimental tools, and language editing of the manuscript. The research ideas, methods, and conclusions are the authors' own. All AI-assisted content was reviewed and verified by the authors, who take full responsibility for the manuscript and the reported results.
{\small
\bibliographystyle{ieeenat_fullname}
\bibliography{references}

\begin{thebibliography}{41}
\providecommand{\natexlab}[1]{#1}
\providecommand{\url}[1]{\texttt{#1}}
\expandafter\ifx\csname urlstyle\endcsname\relax
  \providecommand{\doi}[1]{doi: #1}\else
  \providecommand{\doi}{doi: \begingroup \urlstyle{rm}\Url}\fi

\bibitem[Blattmann et~al.(2023)Blattmann, Dockhorn, Kulal, Mendelevitch,
  Kilian, Lorenz, Levi, English, Voleti, Letts, Jampani, and
  Rombach]{blattmann2023svd}
Andreas Blattmann, Tim Dockhorn, Sumith Kulal, Daniel Mendelevitch, Maciej
  Kilian, Dominik Lorenz, Yam Levi, Zion English, Vikram Voleti, Adam Letts,
  Varun Jampani, and Robin Rombach.
\newblock Stable video diffusion: Scaling latent video diffusion models to
  large datasets.
\newblock \emph{arXiv preprint arXiv:2311.15127}, 2023.

\bibitem[Cao et~al.(2025)Cao, Hallgarten, Li, Dauner, Gu, Wang, Miron, Aiello,
  Li, Gilitschenski, Ivanovic, Pavone, Geiger, and
  Chitta]{cao2025pseudosimulation}
Wei Cao, Marcel Hallgarten, Tianyu Li, Daniel Dauner, Xunjiang Gu, Caojun Wang,
  Yakov Miron, Marco Aiello, Hongyang Li, Igor Gilitschenski, Boris Ivanovic,
  Marco Pavone, Andreas Geiger, and Kashyap Chitta.
\newblock Pseudo-simulation for autonomous driving.
\newblock In \emph{Conference on Robot Learning (CoRL)}, pages 4709--4722.
  PMLR, 2025.

\bibitem[Chen et~al.(2026)Chen, Huang, and Bagchi]{gem}
Cheng Chen, Hao Huang, and Saurabh Bagchi.
\newblock {GEM}: Gaussian evolution model for occupancy forecasting and motion
  planning.
\newblock \emph{arXiv preprint arXiv:2605.17682}, 2026.

\bibitem[Chitta et~al.(2023)Chitta, Prakash, Jaeger, Yu, Renz, and
  Geiger]{chitta2022transfuser}
Kashyap Chitta, Aditya Prakash, Bernhard Jaeger, Zehao Yu, Katrin Renz, and
  Andreas Geiger.
\newblock {TransFuser}: Imitation with transformer-based sensor fusion for
  autonomous driving.
\newblock \emph{IEEE Transactions on Pattern Analysis and Machine
  Intelligence}, 45\penalty0 (11):\penalty0 12878--12895, 2023.

\bibitem[Dauner et~al.(2023)Dauner, Hallgarten, Geiger, and
  Chitta]{dauner2023pdm}
Daniel Dauner, Marcel Hallgarten, Andreas Geiger, and Kashyap Chitta.
\newblock Parting with misconceptions about learning-based vehicle motion
  planning.
\newblock In \emph{Conference on Robot Learning (CoRL)}, pages 1268--1281,
  2023.

\bibitem[Dauner et~al.(2024)Dauner, Hallgarten, Li, Weng, Huang, Yang, Li,
  Gilitschenski, Ivanovic, Pavone, Geiger, and Chitta]{dauner2024navsim}
Daniel Dauner, Marcel Hallgarten, Tianyu Li, Xinshuo Weng, Zhiyu Huang, Zetong
  Yang, Hongyang Li, Igor Gilitschenski, Boris Ivanovic, Marco Pavone, Andreas
  Geiger, and Kashyap Chitta.
\newblock {NAVSIM}: Data-driven non-reactive autonomous vehicle simulation and
  benchmarking.
\newblock In \emph{NeurIPS}, pages 28706--28719, 2024.

\bibitem[Gu et~al.(2024)Gu, Yin, Jin, Guo, Wang, Li, Zhang, and
  Long]{gu2024dome}
Songen Gu, Wei Yin, Bu Jin, Xiaoyang Guo, Junming Wang, Haodong Li, Qian Zhang,
  and Xiaoxiao Long.
\newblock {DOME}: Taming diffusion model into high-fidelity controllable
  occupancy world model.
\newblock \emph{arXiv preprint arXiv:2410.10429}, 2024.

\bibitem[Huang et~al.(2024)Huang, Zheng, Zhang, Zhou, and
  Lu]{huang2024gaussianformer}
Yuanhui Huang, Wenzhao Zheng, Yunpeng Zhang, Jie Zhou, and Jiwen Lu.
\newblock {GaussianFormer}: Scene as gaussians for vision-based {3D} semantic
  occupancy prediction.
\newblock In \emph{European Conference on Computer Vision (ECCV)}, pages
  376--393, 2024.

\bibitem[Karnchanachari et~al.(2024)Karnchanachari, Geromichalos, Tan, Li,
  Eriksen, Yaghoubi, Mehdipour, Bernasconi, Fong, Guo, and
  Caesar]{karnchanachari2024nuplan}
Napat Karnchanachari, Dimitris Geromichalos, Kok~Seang Tan, Nanxiang Li,
  Christopher Eriksen, Shakiba Yaghoubi, Noushin Mehdipour, Gianmarco
  Bernasconi, Whye~Kit Fong, Yiluan Guo, and Holger Caesar.
\newblock Towards learning-based planning: The {nuPlan} benchmark for
  real-world autonomous driving.
\newblock In \emph{IEEE International Conference on Robotics and Automation
  (ICRA)}, pages 629--636, 2024.

\bibitem[Li et~al.(2026{\natexlab{a}})Li, Jin, Zhu, Liu, Li, Guo, Cai, Ma, Jin,
  Zhao, Yang, and Zeng]{li2025nuplanocc}
Bohan Li, Xin Jin, Hu Zhu, Hongsi Liu, Ruikai Li, Jiazhe Guo, Kaiwen Cai, Chao
  Ma, Yueming Jin, Hao Zhao, Xiaokang Yang, and Wenjun Zeng.
\newblock Scaling up occupancy-centric driving scene generation: Dataset and
  method.
\newblock \emph{IEEE Transactions on Pattern Analysis and Machine
  Intelligence}, 48\penalty0 (10):\penalty0 12384--12400, 2026{\natexlab{a}}.

\bibitem[Li et~al.(2026{\natexlab{b}})Li, Liu, Hu, Wu, Ma, Wu, Han, Hao, Liu,
  Zhan, Deng, Zhu, and Zhang]{li2026metis}
Jingyu Li, Zhe Liu, Dongnan Hu, Junjie Wu, Zipei Ma, Wenxiao Wu, Chao Han,
  Zhihui Hao, Zhikang Liu, Kun Zhan, Jiankang Deng, Xiatian Zhu, and Li Zhang.
\newblock {Metis}: A generalizable and efficient world-action model for
  autonomous driving and urban navigation.
\newblock \emph{arXiv preprint arXiv:2606.15869}, 2026{\natexlab{b}}.

\bibitem[Li et~al.(2026{\natexlab{c}})Li, Wu, Hu, Huang, Sun, Hao, Lang, Zhu,
  and Zhang]{li2026sgdrive}
Jingyu Li, Junjie Wu, Dongnan Hu, Xiangkai Huang, Bin Sun, Zhihui Hao, Xianpeng
  Lang, Xiatian Zhu, and Li Zhang.
\newblock {SGDrive}: Scene-to-goal hierarchical world cognition for autonomous
  driving.
\newblock In \emph{Proceedings of the IEEE/CVF Conference on Computer Vision
  and Pattern Recognition (CVPR)}, pages 4032--4042, 2026{\natexlab{c}}.

\bibitem[Li et~al.(2025{\natexlab{a}})Li, Li, Lan, Xie, Zhang, Liu, Wu, Yu, and
  Alvarez]{li2025hydramdppp}
Kailin Li, Zhenxin Li, Shiyi Lan, Yuan Xie, Zhizhong Zhang, Jiayi Liu, Zuxuan
  Wu, Zhiding Yu, and Jose~M. Alvarez.
\newblock {Hydra-MDP++}: Advancing end-to-end driving via expert-guided
  hydra-distillation.
\newblock \emph{arXiv preprint arXiv:2503.12820}, 2025{\natexlab{a}}.

\bibitem[Li et~al.(2026{\natexlab{d}})Li, Pan, Du, Wei, Wang, Liu, and
  Chen]{li2026gaussianseed}
Xinzhuo Li, Xianghui Pan, Jiayuan Du, Wei Wei, Liuyi Wang, Chengju Liu, and
  Qijun Chen.
\newblock {GaussianSeed}: Hierarchical gaussian seeding for high-resolution
  {3D} occupancy prediction.
\newblock \emph{arXiv preprint arXiv:2607.20071}, 2026{\natexlab{d}}.

\bibitem[Li et~al.(2025{\natexlab{b}})Li, Wang, Liu, He, Fan, and
  Zhang]{li2025wote}
Yingyan Li, Yuqi Wang, Yang Liu, Jiawei He, Lue Fan, and Zhaoxiang Zhang.
\newblock End-to-end driving with online trajectory evaluation via {BEV} world
  model.
\newblock In \emph{Proceedings of the IEEE/CVF International Conference on
  Computer Vision (ICCV)}, pages 27137--27146, 2025{\natexlab{b}}.

\bibitem[Li et~al.(2026{\natexlab{e}})Li, Shang, Liu, Zhan, Wang, Wang, Chen,
  Wang, An, Tang, Hou, Fan, and Zhang]{li2026drivevlaw0}
Yingyan Li, Shuyao Shang, Weisong Liu, Bing Zhan, Haochen Wang, Yuqi Wang,
  Yuntao Chen, Xiaoman Wang, Yasong An, Chufeng Tang, Lu Hou, Lue Fan, and
  Zhaoxiang Zhang.
\newblock {DriveVLA-W0}: World models amplify data scaling law in autonomous
  driving.
\newblock In \emph{International Conference on Learning Representations
  (ICLR)}, pages 7890--7911, 2026{\natexlab{e}}.

\bibitem[Li et~al.(2026{\natexlab{f}})Li, Xiong, Guo, Li, Yan, Xu, Zhou, Chen,
  Sun, Wang, Ma, Chen, Ye, Liu, and Wang]{li2026recogdrive}
Yongkang Li, Kaixin Xiong, Xiangyu Guo, Fang Li, Sixu Yan, Gangwei Xu, Lijun
  Zhou, Long Chen, Haiyang Sun, Bing Wang, Kun Ma, Guang Chen, Hangjun Ye,
  Wenyu Liu, and Xinggang Wang.
\newblock {ReCogDrive}: A reinforced cognitive framework for end-to-end
  autonomous driving.
\newblock In \emph{International Conference on Learning Representations
  (ICLR)}, pages 157518--157556, 2026{\natexlab{f}}.

\bibitem[Liang et~al.(2025)Liang, Yu, Luo, Iyer, Dong, Zhou, Ghosh, Lewis, Yih,
  Zettlemoyer, and Lin]{liang2025mot}
Weixin Liang, Lili Yu, Liang Luo, Srinivasan Iyer, Ning Dong, Chunting Zhou,
  Gargi Ghosh, Mike Lewis, {Wen-tau} Yih, Luke Zettlemoyer, and Xi~Victoria
  Lin.
\newblock {Mixture-of-Transformers}: A sparse and scalable architecture for
  multi-modal foundation models.
\newblock \emph{Transactions on Machine Learning Research (TMLR)}, 2025.

\bibitem[Liao et~al.(2025)Liao, Chen, Yin, Jiang, Wang, Yan, Zhang, Li, Zhang,
  Zhang, and Wang]{liao2025diffusiondrive}
Bencheng Liao, Shaoyu Chen, Haoran Yin, Bo Jiang, Cheng Wang, Sixu Yan, Xinbang
  Zhang, Xiangyu Li, Ying Zhang, Qian Zhang, and Xinggang Wang.
\newblock {DiffusionDrive}: Truncated diffusion model for end-to-end autonomous
  driving.
\newblock In \emph{IEEE/CVF Conference on Computer Vision and Pattern
  Recognition (CVPR)}, pages 12037--12047, 2025.

\bibitem[Lipman et~al.(2023)Lipman, Chen, Ben-Hamu, Nickel, and
  Le]{lipman2023flowmatching}
Yaron Lipman, Ricky T.~Q. Chen, Heli Ben-Hamu, Maximilian Nickel, and Matt Le.
\newblock Flow matching for generative modeling.
\newblock In \emph{International Conference on Learning Representations
  (ICLR)}, 2023.

\bibitem[Liu et~al.(2026)Liu, Xu, Li, Sun, Hao, She, Zhu, and
  Zhang]{liu2026uniworldvla}
Qiqi Liu, Huan Xu, Jingyu Li, Bin Sun, Zhihui Hao, Dangen She, Xiatian Zhu, and
  Li Zhang.
\newblock {Uni-World VLA}: Interleaved world modeling and planning for
  autonomous driving.
\newblock \emph{arXiv preprint arXiv:2603.27287}, 2026.

\bibitem[Lu et~al.(2025)Lu, Jia, Li, Chen, Wang, Tang, and Huang]{gwm}
Guanxing Lu, Baoxiong Jia, Puhao Li, Yixin Chen, Ziwei Wang, Yansong Tang, and
  Siyuan Huang.
\newblock {GWM}: Towards scalable gaussian world models for robotic
  manipulation.
\newblock In \emph{IEEE/CVF International Conference on Computer Vision
  (ICCV)}, pages 9263--9274, 2025.

\bibitem[Ma et~al.(2026)Ma, Xu, and King]{gswam4d}
Yueen Ma, Zenglin Xu, and Irwin King.
\newblock {4DGS-WAM}: Bridging past and future with an object-centric world
  action model based on {4D} gaussian splatting.
\newblock \emph{arXiv preprint arXiv:2608.25956}, 2026.

\bibitem[{OpenScene Contributors}(2023)]{openscene2023}
{OpenScene Contributors}.
\newblock {OpenScene}: The largest up-to-date {3D} occupancy prediction
  benchmark in autonomous driving.
\newblock Dataset, 2023.

\bibitem[Park et~al.(2026)Park, Sanghvi, Weng, Hunt, Tanaka, Fujiyoshi, and
  Kitani]{latentworld}
Jinhyung Park, Navyata Sanghvi, Erica Weng, Shawn Hunt, Shinya Tanaka, Hironobu
  Fujiyoshi, and Kris Kitani.
\newblock Grounded latents for entity-centric {4D} scene generation.
\newblock In \emph{IEEE/CVF Conference on Computer Vision and Pattern
  Recognition (CVPR)}, pages 21420--21430, 2026.

\bibitem[Peebles and Xie(2023)]{peebles2023dit}
William Peebles and Saining Xie.
\newblock Scalable diffusion models with transformers.
\newblock In \emph{IEEE/CVF International Conference on Computer Vision
  (ICCV)}, pages 4195--4205, 2023.

\bibitem[Shen et~al.(2026)Shen, Zhang, Liao, Li, Tan, Wang, Yan, and
  Wang]{shen2026wamsurvey}
Qiuhong Shen, Shihua Zhang, Yue Liao, Qi Li, Zhenxiong Tan, Shizun Wang,
  Shuicheng Yan, and Xinchao Wang.
\newblock World action models: A survey.
\newblock \emph{arXiv preprint arXiv:2606.20781}, 2026.

\bibitem[Shi et~al.(2026)Shi, Xu, Shi, Sheng, Zhang, and
  Jiang]{shi2026drivewam}
Chen Shi, Jinrui Xu, Shaoshuai Shi, Kehua Sheng, Bo Zhang, and Li Jiang.
\newblock {DriveWAM}: Video generative priors enable scalable world-action
  modeling for autonomous driving.
\newblock In \emph{NeurIPS}, 2026.

\bibitem[{Team Wan} et~al.(2025){Team Wan}, Wang, Ai, Wen, Mao, Xie, Chen, Yu,
  Zhao, Yang, et~al.]{wan2025wan}
{Team Wan}, Ang Wang, Baole Ai, Bin Wen, Chaojie Mao, {Chen-Wei} Xie, Di Chen,
  Feiwu Yu, Haiming Zhao, Jianxiao Yang, et~al.
\newblock {Wan}: Open and advanced large-scale video generative models.
\newblock \emph{arXiv preprint arXiv:2503.20314}, 2025.

\bibitem[Wang et~al.(2024)Wang, Liu, Meng, Yan, Wang, Yang, Liu, Hou, and
  Cheng]{wang2024opus}
Jiabao Wang, Zhaojiang Liu, Qiang Meng, Liujiang Yan, Ke Wang, Jie Yang, Wei
  Liu, Qibin Hou, and {Ming-Ming} Cheng.
\newblock {OPUS}: Occupancy prediction using a sparse set.
\newblock In \emph{Advances in Neural Information Processing Systems
  (NeurIPS)}, pages 119861--119885, 2024.

\bibitem[Wang et~al.(2026)Wang, Yang, Bai, Zhang, Liu, Zheng, Long, Lu, and
  Lu]{drivejepa2026}
Linhan Wang, Zichong Yang, Chen Bai, Guoxiang Zhang, Xiaotong Liu, Xiaoyin
  Zheng, {Xiao-Xiao} Long, {Chang-Tien} Lu, and Cheng Lu.
\newblock {Drive-JEPA}: Video {JEPA} meets multimodal trajectory distillation
  for end-to-end driving.
\newblock \emph{arXiv preprint arXiv:2601.22032}, 2026.

\bibitem[Xia et~al.(2026)Xia, Li, Zhou, Yao, Xiong, Sun, Wang, Ma, Chen, Ye,
  Liu, and Wang]{xia2026drivelaw}
Tianze Xia, Yongkang Li, Lijun Zhou, Jingfeng Yao, Kaixin Xiong, Haiyang Sun,
  Bing Wang, Kun Ma, Guang Chen, Hangjun Ye, Wenyu Liu, and Xinggang Wang.
\newblock {DriveLaW}: Unifying planning and video generation in a latent
  driving world.
\newblock In \emph{IEEE/CVF Conference on Computer Vision and Pattern
  Recognition (CVPR)}, pages 39701--39712, 2026.

\bibitem[Xing et~al.(2025)Xing, Feng, Chen, Dai, Hu, Xu, Wu, and
  Jiang]{xing2025videosurvey}
Zhen Xing, Qijun Feng, Haoran Chen, Qi Dai, Han Hu, Hang Xu, Zuxuan Wu, and
  {Yu-Gang} Jiang.
\newblock A survey on video diffusion models.
\newblock \emph{ACM Computing Surveys}, 57\penalty0 (2):\penalty0 41:1--41:42,
  2025.

\bibitem[Xu et~al.(2026)Xu, Zhong, Shu, Jia, Li, Bian, Zhang, Zhang, Xie, Yang,
  and Yin]{xu2026eponav2}
Jiawei Xu, Zhizhou Zhong, Zhijian Shu, Mingkai Jia, Mingxiao Li, {Jia-Wang}
  Bian, Qian Zhang, Kaicheng Zhang, Jin Xie, Jian Yang, and Wei Yin.
\newblock {EponaV2}: Driving world model with comprehensive future reasoning.
\newblock \emph{arXiv preprint arXiv:2605.14696}, 2026.

\bibitem[Ye et~al.(2026)Ye, Zhang, Lin, Sun, Peng, and Gao]{ye2026autodrivep3}
Yuqi Ye, Zijian Zhang, Junhong Lin, Shangkun Sun, Changhao Peng, and Wei Gao.
\newblock {AutoDrive-P}$^3$: Unified chain of perception--prediction--planning
  thought via reinforcement fine-tuning.
\newblock In \emph{ICLR}, 2026.

\bibitem[Yu et~al.(2023)Yu, Shu, Deng, Lu, Liu, Yu, Yang, Li, and
  Chen]{yu2023flashocc}
Zichen Yu, Changyong Shu, Jiajun Deng, Kangjie Lu, Zongdai Liu, Jiangyong Yu,
  Dawei Yang, Hui Li, and Yan Chen.
\newblock {FlashOcc}: Fast and memory-efficient occupancy prediction via
  channel-to-height plugin.
\newblock \emph{arXiv preprint arXiv:2311.12058}, 2023.

\bibitem[Yuan et~al.(2026)Yuan, Dong, Liu, and Zhao]{fastwam}
Tianyuan Yuan, Zibin Dong, Yicheng Liu, and Hang Zhao.
\newblock {Fast-WAM}: Do world action models need test-time future imagination?
\newblock \emph{arXiv preprint arXiv:2603.16666}, 2026.

\bibitem[Zhang et~al.(2025)Zhang, Tang, Hu, Pan, Guo, Liu, Huang, Yuan, Zhang,
  Long, Cao, and Yin]{zhang2025epona}
Kaiwen Zhang, Zhenyu Tang, Xiaotao Hu, Xingang Pan, Xiaoyang Guo, Yuan Liu,
  Jingwei Huang, Li Yuan, Qian Zhang, {Xiao-Xiao} Long, Xun Cao, and Wei Yin.
\newblock {Epona}: Autoregressive diffusion world model for autonomous driving.
\newblock In \emph{Proceedings of the IEEE/CVF International Conference on
  Computer Vision (ICCV)}, pages 27220--27230, 2025.

\bibitem[Zhao et~al.(2026)Zhao, Jiang, Shi, Liu, Huang, Su, Sui, and
  Wang]{fasterwam}
Weiheng Zhao, Haoyi Jiang, Xin Shi, Liu Liu, Fan Huang, Zhizhong Su, Wei Sui,
  and Xinggang Wang.
\newblock {Faster-WAM}: Efficient inference-time future conditioning for robust
  world action models.
\newblock \emph{arXiv preprint arXiv:2608.04404}, 2026.

\bibitem[Zhao et~al.(2025)Zhao, Fu, Wang, Wang, and Lu]{zhao2025pwm}
Zhida Zhao, Talas Fu, Yifan Wang, Lijun Wang, and Huchuan Lu.
\newblock From forecasting to planning: Policy world model for collaborative
  state-action prediction.
\newblock In \emph{NeurIPS}, pages 149231--149257, 2025.

\bibitem[Zuo et~al.(2026)Zuo, Li, Zheng, Zhu, Zhou, and Lu]{zuo2026vega}
Sicheng Zuo, Yuxuan Li, Wenzhao Zheng, Zheng Zhu, Jie Zhou, and Jiwen Lu.
\newblock {Vega}: Learning to drive with natural language instructions.
\newblock \emph{arXiv preprint arXiv:2603.25741}, 2026.

\end{thebibliography}
}
\clearpage
\appendix
\setcounter{figure}{0}
\setcounter{table}{0}
\setcounter{equation}{0}
\renewcommand{\thefigure}{S\arabic{figure}}
\renewcommand{\thetable}{S\arabic{table}}
\renewcommand{\theequation}{S\arabic{equation}}
\renewcommand{\theHfigure}{supp.\arabic{figure}}
\renewcommand{\theHtable}{supp.\arabic{table}}
\renewcommand{\theHequation}{supp.\arabic{equation}}
\twocolumn[{\centering\Large\bfseries Supplementary Material\par\vspace{1em}}]

\section{Additional Method and Implementation Details}
\label{sec:supp_implementation}

\subsection{Data Construction}
\label{sec:supp_dataset}
We construct the dataset by matching multi-view frames from the
2\,Hz OpenScene trainval recordings~\cite{openscene2023} to
NuPlan-Occ semantic occupancy annotations~\cite{li2025nuplanocc}
using frame identifiers. Both sources are derived from
nuPlan~\cite{karnchanachari2024nuplan}. We split the data by log.
The training split contains 576,025 aligned frames from 1,046 logs,
and the validation split contains 27,115 aligned frames from 61 logs.
We train Gaussian Perception and GaussianAE on the training frames
and pretrain WorldDiT on temporal windows drawn from the training
logs. We reserve the validation logs for evaluation.

We use nuPlan HD maps to refine background and static occupancy
labels into road and road-line classes. Road-line labels take
precedence where the two overlap. All other occupied classes retain
their original labels. Each temporal window contains the current
frame and eight consecutive future frames from the same log at
0.5\,s intervals. Joint world--action training uses 85,109
eligible anchors from the official NAVSIM navtrain split.

\subsection{Gaussian Attributes}
Each Gaussian is represented as
$g_{t,i}=(\mu_{t,i},\sigma_{t,i},r_{t,i},\alpha_{t,i},u_{t,i})$,
where $\mu_{t,i}\in\mathbb{R}^{3}$ is its center,
$\sigma_{t,i}\in\mathbb{R}_{+}^{3}$ contains its scales,
$r_{t,i}\in\mathbb{R}^{4}$ is a unit quaternion,
$\alpha_{t,i}\in[0,1]$ is its opacity, and
$u_{t,i}\in[0,1]^{10}$ contains semantic probabilities
that sum to one. The ten semantic classes describe occupied
scene elements; empty space is not a component of $u_{t,i}$.

Before GaussianAE encoding, we transform and standardize
these attributes to account for their different domains
and numerical scales. Omitting the frame and slot indices
for clarity, the attribute transforms are
\begin{equation}
\begin{aligned}
\mathcal{T}_{\mu}(\mu) &= \mu,
& \mathcal{T}_{\sigma}(\sigma) &= \log \sigma, \\
\mathcal{T}_{r}(r) &= \frac{r}{\|r\|_2},
& \mathcal{T}_{\alpha}(\alpha) &=
\log \frac{\alpha}{1-\alpha}, \\
\mathcal{T}_{u}(u) &= \log u.
\end{aligned}
\label{eq:gaussian_attribute_transforms}
\end{equation}
Logarithms and division are applied elementwise, with
clamping for numerical stability. We concatenate the
transformed attributes into $\mathcal{T}(g_{t,i})
\in\mathbb{R}^{21}$ and standardize each channel:
\begin{equation}
\bar{g}_{t,i}
=
\bigl(\mathcal{T}(g_{t,i})-m_g\bigr)\oslash s_g,
\label{eq:gaussian_attribute_normalization}
\end{equation}
where $m_g,s_g\in\mathbb{R}^{21}$ are fixed channel-wise
means and standard deviations estimated over Gaussian
primitives in the training split, and $\oslash$ denotes
elementwise division. The same statistics are used for
all frames and slots. The normalized attributes
$\bar{g}_{t,i}$ are then passed to the feature embedding
network described in the main paper.

After decoding, we reverse the channel-wise standardization.
Let $\hat v^{(p)}$ denote the resulting output for attribute
$p$. The reconstructed attributes are obtained as
\begin{equation}
\begin{aligned}
\hat{\mu} &= \hat v^{(\mu)},
& \hat{\sigma} &= \exp\!\bigl(\hat v^{(\sigma)}\bigr), \\
\hat r &= \frac{\hat v^{(r)}}{\|\hat v^{(r)}\|_2},
& \hat{\alpha} &=
\operatorname{sigmoid}\!\bigl(\hat v^{(\alpha)}\bigr), \\
\hat u &= \operatorname{softmax}\!\bigl(\hat v^{(u)}\bigr).
\end{aligned}
\label{eq:gaussian_attribute_outputs}
\end{equation}
Log-scales are clamped before exponentiation for numerical
stability. These mappings produce positive scales, unit
quaternions, bounded opacity, and normalized semantic
probabilities.

\subsection{Training Details}
\label{sec:supp_training}

Training proceeds in four stages: Gaussian perception,
Gaussian reconstruction, world pretraining, and joint
world--action training.
Gaussian Perception is trained on the training split of
our OpenScene trainval derived dataset using multi-view images and
their aligned semantic occupancy labels.
GaussianAE is trained on the Gaussian representations
produced by the frozen frontend for the same training frames.
WorldDiT pretraining uses temporal windows from these
training logs, while joint world--action training uses
the 85,109 official NAVSIM navtrain anchors.
The validation split of our constructed dataset is held
out from training and used for occupancy evaluation.

\noindent\textbf{Gaussian Perception.}
We initialize the ResNet-50--FPN image backbone from
OPUS~\cite{wang2024opus} and train the frontend with semantic
occupancy supervision.
Training uses AdamW with a global batch size of 64 for
12 epochs, corresponding to 108,012 optimizer updates.
The learning rate follows a cosine decay schedule from
$5\times10^{-4}$ to $10^{-4}$.
The resulting frontend is frozen in all subsequent stages.

\noindent\textbf{GaussianAE.}
With Gaussian Perception fixed, we train GaussianAE to
reconstruct the geometric and semantic attributes of its
outputs at corresponding Gaussian slots.
The main configuration uses a $512\times32$ latent
representation.
Training uses AdamW with a global batch size of 32 for 20 epochs.
After warmup, the learning rate follows a cosine decay
schedule from $10^{-4}$ to $5\times10^{-6}$.
The trained encoder provides both current-scene conditions
and future-scene targets for world modeling.

\noindent\textbf{World pretraining.}
We train WorldDiT from random initialization for
100 epochs with a global batch size of 64.
After warmup, the learning rate follows a cosine decay
schedule from $10^{-4}$ to $10^{-6}$.
Each temporal window contains the current scene and eight
future scenes at intervals of $0.5$\,s.
Only the world flow-matching objective is used at this stage,
allowing WorldDiT to learn scene dynamics before joint
training with the action expert.

\noindent\textbf{Joint world--action training.}
We retain the pretrained WorldDiT weights and initialize
ActionDiT with compatible world-backbone weights, while
initializing its action input and output layers separately.
The optimizer and learning-rate schedule are reset.
Joint training uses the 85,109 navtrain anchors for
100 epochs with a global batch size of 192.
After warmup, the learning rate follows a cosine decay
schedule from $10^{-4}$ to $10^{-6}$.
Both world and action objectives are optimized.
Gaussian Perception and GaussianAE remain frozen throughout
world pretraining and joint training.

\subsection{Inference Details}
\label{sec:supp_sampling}
Let $S_w$ and $S_a$ denote the numbers of world and action
integration steps. WorldDiT is conditioned on the current
scene latent $z_t$ and the features $H_t$ encoding the causal
ego state and navigation command.
We denote the future latent sequence at flow time $\tau_w$
by $\tilde Z^+_{\tau_w}$.
Flow time describes the generation process from noise
($\tau_w=0$) to scene latents ($\tau_w=1$).

The future latents are initialized with Gaussian noise,
$\tilde Z^+_{\tau_w^0}=\epsilon_w$.
Using uniform flow times $\tau_w^i=i/S_w$, WorldDiT performs
Euler updates for $i=0,\ldots,S_w-1$:
\begin{equation}
\begin{aligned}
\tilde Z^+_{\tau_w^{i+1}}
&=\tilde Z^+_{\tau_w^i}+\frac{1}{S_w}\hat v_w^i,\\
(\hat v_w^i,\mathcal H_w^i)
&=W_{\theta_w}
(\tilde Z^+_{\tau_w^i},\tau_w^i\mid z_t,H_t),
\end{aligned}
\label{eq:supp_world_euler}
\end{equation}
where $W_{\theta_w}$ is WorldDiT with parameters $\theta_w$,
$\hat v_w^i$ is its predicted velocity field, and
$\mathcal H_w^i$ contains the intermediate world features
used to construct the layer-wise key--value cache.

After all world updates, ActionDiT performs $S_a$ uniform
Euler updates using the cache from the last world evaluation.
This cache is computed before the final world update,
at $\tau_w^{S_w-1}=(S_w-1)/S_w$, and remains fixed
throughout action integration.
Our mainline inference setting, W1/A2, uses a cache computed
at $\tau_w=0$.

\subsection{Occupancy Labels and Evaluation}
\label{sec:supp_occ_evaluation}
The occupied classes are other ground/static, vehicle, bicycle,
pedestrian, traffic cone, barrier, construction zone/sign,
generic object, road, and road line. Occupied labels use indices
$0$--$9$, empty uses $10$, and ignored voxels use $255$.
Future predictions are decoded on the corresponding future
frame's local voxel grid. The horizons of $1$, $2$, $3$, and
$4$\,s correspond to the second, fourth, sixth, and eighth
future frames. We evaluate all voxels except those with
ground-truth label $255$.

We report pooled mIoU separately at each forecast horizon.
We sum the confusion matrices over all evaluated samples
to obtain $C=\sum_s C_s$, where $C_s$ is the confusion matrix
for sample $s$ over the eleven valid labels.
Rows represent ground-truth classes, and columns represent
predicted classes. For occupied class $c\in\{0,\ldots,9\}$,
the IoU is
\begin{equation}
\mathrm{IoU}_{c}=
\frac{C(c,c)}{
\sum_{k=0}^{10}\bigl[C(c,k)+C(k,c)\bigr]-C(c,c)}.
\label{eq:supp_class_iou}
\end{equation}
Pooled mIoU is the mean of the occupied-class IoUs,
excluding classes with zero union.
Empty is included in the confusion matrix but excluded
from the class average, so errors between empty and occupied
classes still contribute to the corresponding false
positives and false negatives.
\begin{table*}[t]
\centering
\caption{Planning performance on NAVSIM v1 Navtest.
DriveWAM, EponaV2, and AutoDrive-P$^3$ results are taken from
their original papers; other baseline results and the human
reference follow Table~9 of Metis~\cite{li2026metis}.
IL denotes the imitation-learning variant;
$\ddagger$ denotes reinforcement-learning post-training.
ReCogDrive-IL uses the Base configuration, and
AutoDrive-P$^3$ uses the Detailed configuration.
$^{*}$ indicates the reported backbone size;
-- indicates an unavailable or inapplicable value.
Bold marks the best result among the selected learned
planners for each planning metric, excluding the human reference.}
\label{tab:Navtestv1}
\fontsize{8}{9.2}\selectfont
\setlength{\tabcolsep}{5.0pt}
\begin{tabular}{
@{}>{\columncolor{white}[0pt][\tabcolsep]}l
|*{5}{c}|c|
>{\columncolor{white}[\tabcolsep][0pt]}c@{}
}
\toprule
Method
& NC$\uparrow$
& DAC$\uparrow$
& EP$\uparrow$
& TTC$\uparrow$
& C$\uparrow$
& PDMS$\uparrow$
& Params.$\downarrow$ \\
\midrule
Human Agent
& 100.0 & 100.0 & 87.5 & 100.0 & 99.9
& 94.8 & -- \\

\midrule[0.3pt]
\multicolumn{8}{l}{
\textbf{\textit{Conventional end-to-end planners}}} \\
\midrule[0.3pt]
TransFuser~\cite{chitta2022transfuser}
& 97.7 & 92.8 & 79.2 & 92.8 & \textbf{100.0}
& 84.0 & 56M \\
DiffusionDrive~\cite{liao2025diffusiondrive}
& 98.2 & 96.2 & 82.2 & 94.7 & \textbf{100.0}
& 88.1 & 60M \\
WoTE~\cite{li2025wote}
& 98.5 & 96.8 & 81.9 & 94.9 & 99.9
& 88.3 & -- \\

\midrule[0.3pt]
\multicolumn{8}{l}{
\textbf{\textit{Vision--language planners}}} \\
\midrule[0.3pt]
ReCogDrive-IL~\cite{li2026recogdrive}
& 98.1 & 94.7 & 80.9 & 94.2 & \textbf{100.0}
& 86.5 & 2B \\
SGDrive-IL~\cite{li2026sgdrive}
& 98.6 & 95.1 & 81.2 & 95.4 & \textbf{100.0}
& 87.4 & 2B \\
Vega~\cite{zuo2026vega}
& 98.9 & 95.3 & 81.6 & 96.1 & \textbf{100.0}
& 87.9 & -- \\
AutoDrive-P$^3$ (Detailed)$\ddagger$~\cite{ye2026autodrivep3}
& \textbf{99.1} & 97.4 & 84.8 & 96.5 & \textbf{100.0}
& 90.6 & 3B$^{*}$ \\

\midrule[0.3pt]
\multicolumn{8}{l}{
\textbf{\textit{World--action models}}} \\
\midrule[0.3pt]
Epona~\cite{zhang2025epona}
& 97.9 & 95.1 & 80.4 & 93.8 & 99.9
& 86.2 & 2.5B \\
PWM~\cite{zhao2025pwm}
& 98.6 & 95.9 & 81.8 & 95.4 & \textbf{100.0}
& 88.1 & -- \\
DriveVLA-W0~\cite{li2026drivevlaw0}
& 98.7 & 96.2 & 82.2 & 95.5 & \textbf{100.0}
& 88.4 & 7.5B \\
DriveLaW~\cite{xia2026drivelaw}
& 99.0 & 97.1 & 81.3 & \textbf{96.7} & \textbf{100.0}
& 89.1 & 2.1B \\
Metis~\cite{li2026metis}
& 98.3 & 97.1 & 83.4 & 94.7 & \textbf{100.0}
& 89.1 & 6.1B \\
Uni-World VLA~\cite{liu2026uniworldvla}
& 98.7 & 96.7 & 83.2 & 96.1 & \textbf{100.0}
& 89.4 & -- \\
DriveWAM~\cite{shi2026drivewam}
& 98.3 & 98.1 & 84.3 & 95.2 & \textbf{100.0}
& 90.1 & 13B \\
EponaV2$\ddagger$~\cite{xu2026eponav2}
& 98.6 & 97.9 & 84.8 & 95.7 & \textbf{100.0}
& 90.4 & 6.7B \\

\midrule[0.3pt]
\rowcolor{galadrivemain}
\textbf{GaLaDrive (ours)}
& 98.3
& \textbf{99.1}
& \textbf{84.9}
& 95.1
& \textbf{100.0}
& \textbf{90.8}
& 421M \\
\bottomrule
\end{tabular}
\end{table*}

\subsection{Occupancy-Based Baseline}
\label{sec:supp_occ_baseline}
The occupancy baseline uses a FlashOCC-based perception
frontend~\cite{yu2023flashocc} and a framewise VAE adapted
from DOME~\cite{gu2024dome}. Its scene grid uses the same spatial range and voxel
resolution as the occupancy supervision for Gaussian Perception:
$200\times200\times16$ voxels with a side length of $0.5$\,m,
covering $[-50,50]\times[-50,50]\times[-3,5]$\,m
in the local ego frame.

The VAE embeds each class label in eight dimensions and folds
the vertical dimension into channels for 2D encoding. It uses
a base width of 64, channel multipliers $(1,2,4,8)$, and two
residual blocks per stage. Each frame is encoded and decoded
independently. The latent feature map has shape
$64\times25\times25$ and is rearranged into $625\times64$
tokens. The reconstruction objective is
\begin{equation}
\mathcal L_{\mathrm{VAE}}=
10\mathcal L_{\mathrm{CE}}+\mathcal L_{\mathrm{Lovasz}}
+5\times10^{-5}\mathcal L_{\mathrm{KL}}.
\label{eq:supp_occ_vae}
\end{equation}
Ignored voxels are excluded from reconstruction losses, while
empty remains a valid class. VAE training samples from the
posterior; latent caching and inference use its mean.

The occupancy latents replace the Gaussian latents at the world
expert's input and output interfaces. The WorldDiT--ActionDiT
architecture is retained, and the perception frontend and VAE
remain frozen during world pretraining and joint training.
The comparison therefore measures the effect of the complete
scene representation pipeline, including perception and
compression, on future prediction and planning.
Each stage of the occupancy baseline uses the same training
budget as the corresponding stage of GaLaDrive.

\section{Evaluation on NAVSIM v1}
\label{sec:supp_navsim_v1}

We additionally evaluate GaLaDrive on the 12,146 Navtest scenes
using the NAVSIM v1.1 PDMS protocol~\cite{dauner2024navsim}.
The model architecture, training procedure, and inference settings
follow the main paper.
This single-stage, non-reactive evaluation reports NC, DAC, EP,
TTC, comfort (C), and PDMS.
We mainly compare with planners that
do not use reinforcement learning post-training or learned
PDMS scorers for trajectory selection.

GaLaDrive achieves 90.8 PDMS on NAVSIM v1 Navtest,
outperforming all compared conventional end-to-end planners,
vision--language planners, and world--action models
in Table~\ref{tab:Navtestv1}.
It exceeds DiffusionDrive and WoTE by 2.7 and 2.5 points,
respectively, and improves over Metis and DriveWAM by
1.7 and 0.7 points.
GaLaDrive also outperforms EponaV2 and AutoDrive-P$^3$,
both of which use reinforcement learning
post-training, by 0.4 and 0.2 points, respectively.
GaLaDrive achieves these results without reinforcement
learning post-training or a learned PDMS scorer.
Together with the model-size and runtime results,
these results support semantic Gaussian latents
as a compact representation for accurate and efficient planning.

\section{Component-Level Inference Costs}
\label{sec:supp_runtime}
Table~\ref{tab:components} reports the inference costs of Gaussian Perception, the GaussianAE encoder, and the world--action core on a single NVIDIA A100 with batch size one. The WAM core is measured separately using cached Gaussian latents.
\begin{table}[ht]
\centering
\caption{Inference cost of GaLaDrive components.}
\label{tab:components}
\fontsize{8}{9.2}\selectfont
\setlength{\tabcolsep}{4pt}
\begin{tabular}{lrr}
\toprule
Module & Latency (ms) & Peak memory (GB) \\
\midrule
Gaussian Perception & 41 & 0.77 \\
GaussianAE encoder & 3 & 0.14 \\
World--action core & 96 & 1.95 \\
Full inference path & 140 & 1.95 \\
\bottomrule
\end{tabular}
\end{table}

Gaussian Perception takes 41\,ms, while GaussianAE encodes the scene in 3\,ms. The world--action core takes 96\,ms and has the largest separately measured component latency. The full image-to-trajectory path takes 140\,ms with 1.95\,GB peak GPU memory.

\section{Additional ablations}
\subsection{Latent Capacity and Scene Compression}
\label{sec:supp_compression}
\begin{table}[ht]
\centering
\caption{Effect of latent shape and capacity on Gaussian
reconstruction, planning, and inference latency.
Reconstruction is evaluated against frontend outputs at
corresponding Gaussian slots.
Compression denotes the ratio of Gaussian attribute elements
to latent elements.}
\label{tab:compression}
\fontsize{8}{9.2}\selectfont
\setlength{\tabcolsep}{2.2pt}
\begin{tabular}{lr>{\columncolor{galadrivemain}}rrr}
\toprule
Latent shape
& $64\!\times\!256$
& $512\!\times\!32$
& $1{,}024\!\times\!32$
& $512\!\times\!256$ \\
\midrule
Elements
& 16,384 & 16,384 & 32,768 & 131,072 \\
Compression
& $36.9\times$ & $36.9\times$
& $18.5\times$ & $4.6\times$ \\
\midrule
Position error (m)$\downarrow$
& 0.185 & \textbf{0.160} & 0.163 & 0.199 \\
Scale MAE (m)$\downarrow$
& 0.0317 & 0.0293 & \textbf{0.0276} & 0.0303 \\
Rotation error ($^\circ$)$\downarrow$
& 13.53 & 12.57 & \textbf{12.21} & 12.78 \\
Opacity MAE$\downarrow$
& 0.0235 & 0.0190 & \textbf{0.0186} & 0.0193 \\
Semantic retention (\%)$\uparrow$
& 79.42 & 96.88 & \textbf{97.68} & 97.14 \\
\midrule
Latency(ms)$\downarrow$ & \textbf{129} & 140 & 184 & 148 \\
\midrule
Navhard EPDMS$\uparrow$
& 31.4 & 36.7 & \textbf{37.2} & 36.4 \\
Navtest EPDMS$\uparrow$
& 84.5 & 90.0 & \textbf{90.1} & 88.9 \\
\bottomrule
\end{tabular}
\end{table}

Table~\ref{tab:compression} examines how latent shape and
capacity affect Gaussian reconstruction, planning, and
inference latency.
Position error measures the Euclidean distance between
corresponding Gaussian centers, while scale MAE measures
the mean absolute error across the three scale components.
Both are reported in meters.
Rotation error measures the angular difference between
normalized quaternions, computed as
$2\arccos(|\hat r^\top r|)$ and reported in degrees.
Opacity MAE measure errors in opacity.
Semantic retention is the percentage of Gaussian slots
whose highest-response semantic class is preserved after
reconstruction.
All reconstruction metrics are averaged over the evaluated
frames and Gaussian slots.

At the same capacity of 16,384 elements, $512\times32$
outperforms $64\times256$ on all reconstruction and planning
metrics.
Semantic retention increases from 79.42\% to 96.88\%,
while Navhard and Navtest EPDMS improve from 31.4 and
84.5 to 36.7 and 90.0, respectively.
Latency increases from 129 to 140\,ms.
This comparison suggests that allocating capacity to more
latent tokens preserves scene information more effectively
than using fewer tokens with wider channels, with an
additional inference cost of 11\,ms.

Increasing the token count further is also more effective
than increasing channel width.
The $1,024\times32$ configuration improves most reconstruction
metrics over $512\times32$, raises semantic retention to
97.68\%, and achieves the highest planning scores of
37.2 on Navhard and 90.1 on Navtest.
However, its latency rises from 140 to 184\,ms.
In contrast, widening the channels to $512\times256$
provides only a small improvement in semantic reconstruction
and lowers the planning scores to 36.4 and 88.9,
while latency remains close to the default at 148\,ms.
Despite using only one-quarter as many latent elements,
$1,024\times32$ outperforms $512\times256$ on every
reconstruction and planning metric.
This suggests that a larger latent channel dimension may
increase the learning difficulty for WorldDiT.

These results highlight the importance of latent token count
for scene compression and downstream world--action modeling,
as well as its effect on inference cost.
We retain $512\times32$ as our compact default:
it uses half as many elements as $1,024\times32$ and
reduces latency by 44\,ms, with EPDMS differences of only
0.5 on Navhard and 0.1 on Navtest.
It therefore provides a balance between planning quality
and inference efficiency, while achieving a $36.9\times$
reduction in attribute elements.

\subsection{Shared Slot Positional Embeddings}
\label{sec:supp_slot_pe}

We compare GaussianAE with and without slot positional embeddings
to examine whether this index information helps preserve
geometry and semantics during compression.
We evaluate reconstruction by comparing the Gaussian
attributes before encoding and after decoding, using
the same metrics as in Table~\ref{tab:compression}.
In the variant without shared slot embeddings, we remove
the slot embeddings from the encoder inputs and use
independent learnable queries in the decoder.


\begin{table}[t]
\centering
\caption{Effect of shared slot positional embeddings on
Gaussian reconstruction. PE denotes the learnable slot
embeddings shared by the encoder and decoder.
Bold indicates the better result for each metric.}
\label{tab:PE_ablation}
\footnotesize
\setlength{\tabcolsep}{5pt}
\begin{tabular}{@{}l>{\columncolor{galadrivemain}}cc@{}}
\toprule
Metric & With PE & Without PE \\
\midrule
Position error (m)$\downarrow$
& \textbf{0.160} & 0.358 \\
Scale MAE (m)$\downarrow$
& \textbf{0.0293} & 0.0411 \\
Rotation error ($^\circ$)$\downarrow$
& \textbf{12.57} & 16.49 \\
Opacity MAE$\downarrow$
& \textbf{0.0190} & 0.0370 \\
Semantic retention (\%)$\uparrow$
& \textbf{96.88} & 82.79 \\
\bottomrule
\end{tabular}
\end{table}

As shown in Table~\ref{tab:PE_ablation}, shared slot embeddings
improve all 5 reconstruction metrics.
Position error decreases from 0.358 to 0.160\,m, while
semantic retention increases from 82.79\% to 96.88\%,
a gain of 14.09 percentage points.
Scale, rotation, and opacity errors also decrease.
The improvements support this
design for preserving geometric and semantic attributes
through the compact latent representation.

\section{Additional Visualizations}
\label{sec:supp_visualizations}

\begin{figure*}[t]
    \centering
    \includegraphics[width=0.94\textwidth]
        {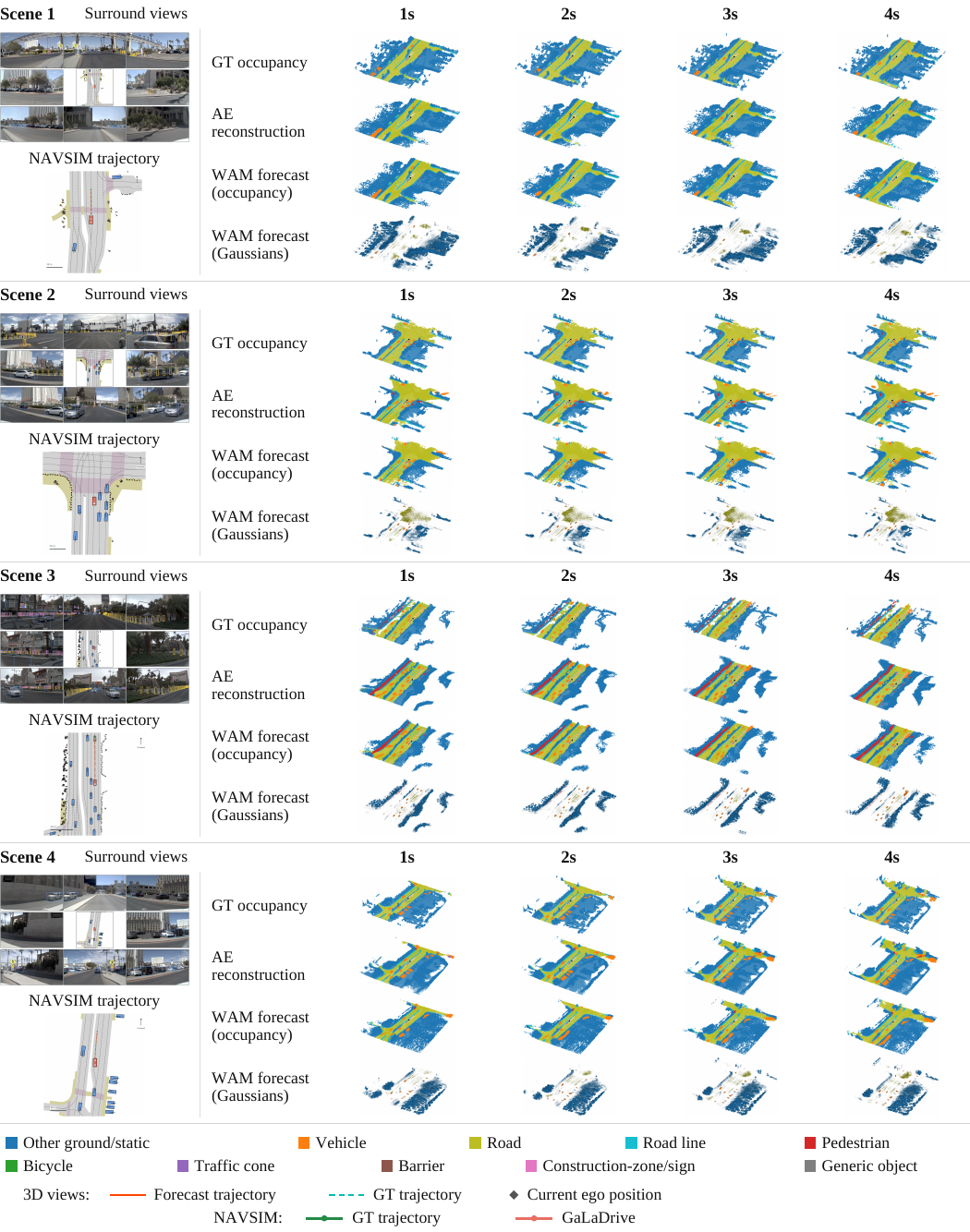}
    \caption{
        Additional visualizations for Scenes 1--4.
        Each scene compares ground-truth occupancy,
        GaussianAE reconstruction, predicted occupancy,
        and predicted Gaussian primitives at four future horizons.
        The left column shows surround-view observations
        and NAVSIM trajectory visualizations.
    }
    \label{fig:supp_vis_1}
\end{figure*}

\begin{figure*}[t]
    \centering
    \includegraphics[width=0.94\textwidth]
        {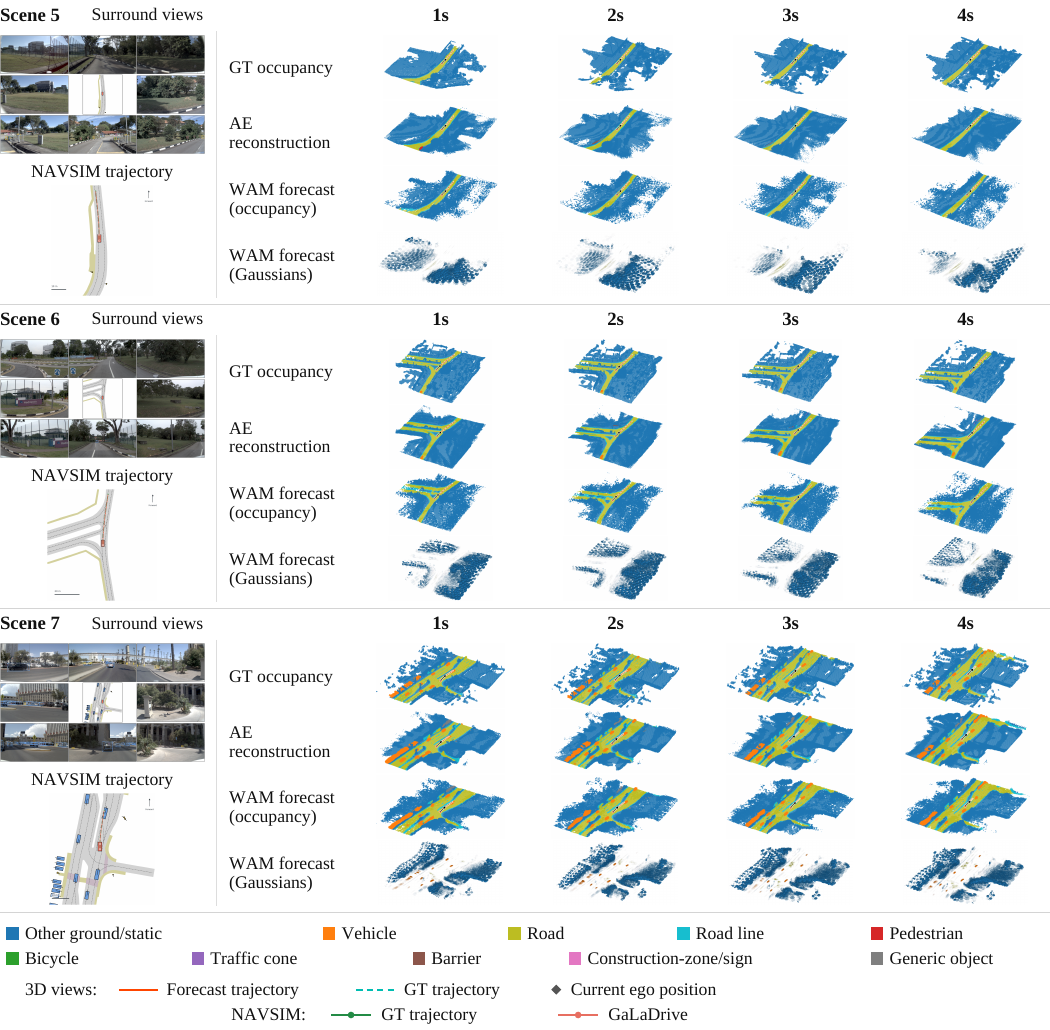}
    \caption{
        Additional visualizations for Scenes 5--7,
        following the layout and color scheme
        in Fig.~\ref{fig:supp_vis_1}.
    }
    \label{fig:supp_vis_2}
\end{figure*}

Figures~\ref{fig:supp_vis_1} and~\ref{fig:supp_vis_2}
present seven additional scenes at 1, 2, 3, and 4\,s.
We show ground-truth occupancy, GaussianAE reconstruction,
and future predictions in both occupancy and Gaussian form.
The forecasts preserve the main road layout and capture
changes in local scene structure as the ego vehicle moves.
Surround-view images and NAVSIM trajectory visualizations
provide context for relating these world predictions
to the planned trajectories.
The bounding boxes shown in the surround-view images
are for visualization only.
The model receives images without these overlays.

\clearpage
\end{document}